\documentclass[11pt,a4paper]{article}

\usepackage[utf8]{inputenc}
\usepackage[T1]{fontenc}
\usepackage{lmodern}
\usepackage[margin=2.5cm]{geometry}
\usepackage{amsmath,amssymb}
\usepackage{booktabs}
\usepackage{graphicx}
\usepackage{xcolor}
\usepackage{float}
\usepackage[numbers,sort&compress]{natbib}
\usepackage{xr-hyper}   
\usepackage[colorlinks=true,linkcolor=blue!50!black,citecolor=blue!50!black,urlcolor=blue!50!black]{hyperref}
\usepackage{algorithm}
\usepackage[noend]{algpseudocode}
\usepackage{listings}
\lstdefinestyle{prompt}{basicstyle=\scriptsize\ttfamily,columns=fixed,basewidth=0.5em,keepspaces=true,breaklines=true,breakatwhitespace=true,breakindent=1em,frame=single,rulecolor=\color{gray},aboveskip=0.6em,belowskip=0.6em,showstringspaces=false}
\algrenewcommand\algorithmicrequire{\textbf{Input:}}
\algrenewcommand\algorithmicensure{\textbf{Output:}}

\newif\ifevidmode
\evidmodefalse
\newcommand{\ev}[2]{\ifevidmode#2\textsuperscript{\textcolor{gray}{\tiny #1}}\else#2\fi}
\newif\ifshowdrafts   
\showdraftsfalse
\newcommand{\tbd}[1]{\ifshowdrafts\textcolor{red}{\textbf{[TBD: #1]}}\else\expandafter\ignorespaces\fi}
\newcommand{\note}[1]{\ifshowdrafts\textcolor{blue}{\textit{[Note: #1]}}\else\expandafter\ignorespaces\fi}

\title{FR-LoD3: Adding Fa\c{c}ade Openings to LoD2 Building Models by Multi-View Fusion and Multimodal LLM Review}
\author{Lin Chen}

\date{Institute of Photogrammetry and GeoInformation, Leibniz University Hannover \\
chen@ipi.uni-hannover.de}

\begin{document}
\maketitle

\begin{abstract}
Many building-level analyses, such as renovation planning and daylight assessment, need the windows and doors of the fa\c{c}ades, which LoD2 city models do not contain. This paper presents FR-LoD3 (Fusion and Review), which adds openings to a LoD2 model reconstructed using building footprint and aerial laser scanning data. A zero-shot open-set detector finds openings on rectified views of each wall and on the original images of these views; each detection is corrected for the parallax of its view, and the detections are fused by a vote in which each view counts only where it sees the wall. A multimodal large language model (MLLM) then reviews the openings of the whole building on nadir, oblique and rectified images and returns typed edits, such as deleting an opening or adding one like an existing one. Deterministic code checks each edit and computes the 3D geometry of every added or changed opening; the MLLM outputs no image coordinates or 3D geometry. To evaluate the method, openings are matched in 3D against LoD3 ground truth on \ev{E484}{32} fa\c{c}ades of \ev{E483}{19} buildings of the TUM2TWIN campus. The fused opening detections from open-set detectors achieve reasonable performance, and MLLM review further improves recall of the opening. 
The review also recovers openings on walls that the selected views hardly cover. The effects made by the editing steps from the MLLM review, as well cost of MLLM API call and the running time of the whole pipeline are carefully analyzed. The reconstructed LoD3 models can be viewed by clicking \href{ https://childhoo.github.io/b3d-showcase/}{here}. 
\tbd{Release sentence: code, selection list and figures (owner).}
\note{Abstract revised 2026-12-08 from Sec.~6 (same ledger IDs).}
\end{abstract}

\section{Introduction}
\label{sec:intro}
\begin{figure}[t]
  \centering
  \includegraphics[width=\linewidth]{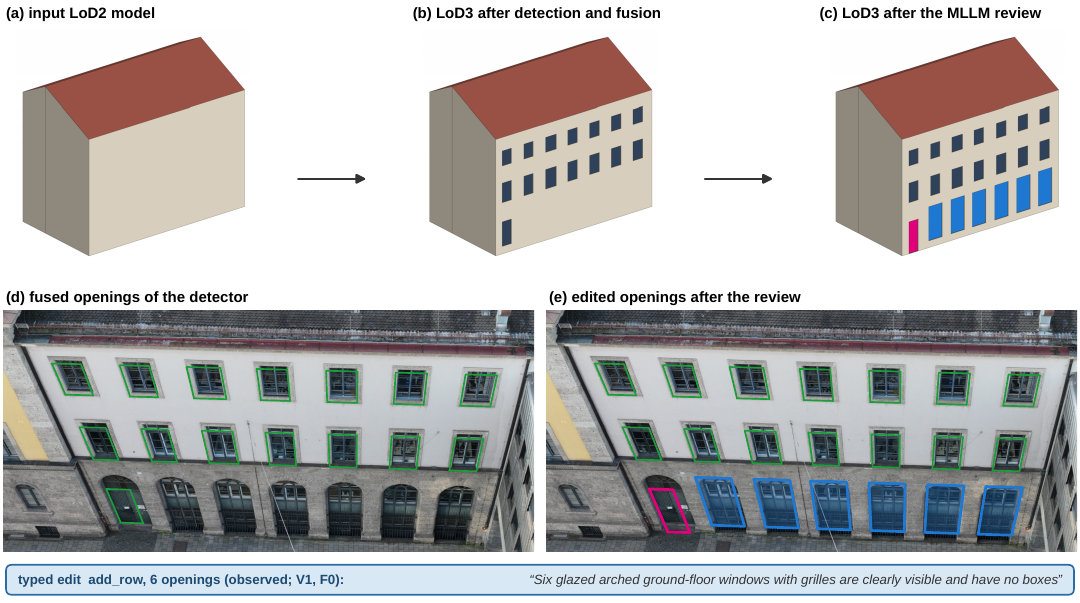}
  \caption{Adding openings to a LoD2 model, on a building of the TUM2TWIN campus chosen for illustration. (a) The input LoD2 model has no openings. (b) The detector finds the windows of the upper storeys, but on the ground floor only the entrance, as a window. (c) The MLLM review adds the windows of the ground floor (blue) and changes the entrance to a door (magenta). (d)--(e) The openings of the street fa\c{c}ade before and after the review, in an oblique UAV image; green: openings of the detector, unchanged. The \ev{E374}{six} added windows come from a single typed edit (bottom), whose reason is the model's own. Against the ground truth, the true positives on this fa\c{c}ade rise from \ev{E371}{14} to \ev{E372}{20} of \ev{E373}{21}. \note{Building 4959322, W0 = selected fa\c{c}ade D23, prun 20261207T230900Z-dfad96 (review 1; reviews 2 and 3 make the same edits there), script notes/figure-drafts/src/fig\_teaser.py. Check for people before submission; credit TUM2TWIN, CC BY 4.0.}}
  \label{fig:teaser}
\end{figure}

Semantic 3D city models describe buildings at increasing levels of detail (LoD): LoD2 models represent the building with its roof structure, and LoD3 models add architectural detail, in particular the openings of the fa\c{c}ades
\cite{biljecki2016lod,kutzner2020citygml3}. LoD2 suffices for analyses that treat a building as a volume with attributes, such as solar potential or the energy demand of a district \cite{ortak2026lod3scaled}. Planning the renovation of a building, simulating the energy use of renovation alternatives and assessing daylight, however, need the number, size and position of its windows and doors \cite{yu2025si3fp,ortak2026lod3scaled}. LoD2 models can now be
reconstructed automatically at national scale from airborne laser scanning (ALS) and building footprints \cite{peters2022roofer}. LoD3 models cannot: the 3DBAG leaves them out ``since they require manual work'' \cite{peters2022roofer}. Adding openings (windows and doors) to an existing LoD2 model is therefore the natural next step towards LoD3 at scale, and it is the task of this paper.

Most approaches follow the same image-based route: images are rectified onto the walls of the LoD2 model, a detector finds openings in the rectified views, and the detections are projected back onto the walls, with oblique aerial, UAV, street-level or mobile-mapping images and with trained or zero-shot detectors
\cite{xia2025enriching,otepka2026comparison,kim2025automated,tang2025texture2lod3,yu2025si3fp,deblock2025cityjson}.
This route can only find what the rectified views show. Openings are missed where neighbouring buildings or trees occlude the wall \cite{kim2025automated}, and steeper viewing angles that improve detection also increase occlusion
\cite{otepka2026comparison}; regularisation, which aligns the detected windows in rows and columns and gives similar windows a common size, does not recover openings the detector missed \cite{xia2025enriching}, and keeping only openings detected in at least two images discards, by construction, an
opening seen in a single view \cite{deblock2025cityjson,yu2025si3fp}. The evaluation does not show where openings are lost either: results are reported as pixel scores \cite{otepka2026comparison,tang2025texture2lod3}, as detector average
precision \cite{xia2025enriching} or as counts whose ground truth and matching rule are not stated \cite{kim2025automated}. None of these shows whether a missed opening is due to the detection step, to an error of the LoD2 walls or to a wall that no image covers.

Multimodal large language models (MLLMs) can look at the original images of a whole building and could recover what the detector misses. First attempts give the model control over geometry: an agent corrects segmentation masks and returns
the coordinates of the openings \cite{kanna2026svi2lod3}, or writes Blender modelling scripts that generate the geometry of the whole building \cite{pantojarosero2026astralod3,cui2026arch3d}. None of these works measures what the model adds: none scores the same pipeline once with the model step and once without it against 3D ground truth, and the authors of ARCH3D list failure modes of the agent, among them stopping too early and different results across runs \cite{cui2026arch3d}. For indoor as-built BIM, Pano2BIM separates the roles: the model decides what an object is, and tools compute where it is \cite{castanomolina2026pano2bim}.


This paper combines the geometric reconstruction of LoD2 model, detection of openings and review of the detected openings via MLLM into one complete pipeline for generating LoD3 model (Fig.~\ref{fig:teaser}). For evaluation, this paper matches opening instances in the LoD3 ground truth of the TUM2TWIN campus \cite{wysocki2026tum2twin}, on \ev{E483}{19} buildings, among which \ev{E1}{12} used for development and \ev{E486}{7} only for testing. Tiers of image coverage, computed from the views alone, separate failures of the detector on well-seen walls from walls that are missing or hardly seen. Openings are scored on \ev{E484}{32} fa\c{c}ades that a reviewer selected from pictures without predictions, and the list was frozen before any score on it was computed. GT-LOD3 \cite{kim2026gtlod3} also evaluates on a few fa\c{c}ades, but according to its released code only one of them is from the TUM2TWIN dataset.

The contributions of this paper are:
\begin{itemize}
  \item A fusion of zero-shot detections over the views of a wall
        that corrects every box for the parallax of its own view and lets each view vote only where it sees the wall;
  \item An MLLM review of the openings of the whole building in which
        the model only returns typed edits to the fused openings, checked and applied by deterministic code;
  \item A comprehensive evaluation based on 3D instance evaluation of openings per ground-truth wall,
        with image-coverage tiers computed without the ground-truth openings and a fa\c{c}ade selection recorded before scoring.
\end{itemize}

\section{Related work}
\label{sec:related}
\paragraph{LoD2 reconstruction from airborne laser scanning.}
Methods that assemble the model from detected roof planes partition the footprint or select faces from candidate planes: 3DBAG \cite{peters2022roofer} partitions the footprint by detected roof planes with a graph-cut optimisation and extrudes the parts, and City3D \cite{huang2022city3d} selects faces from intersecting candidate planes and infers vertical walls where footprints are missing. Both report the fit to the input point cloud rather than the accuracy against a reference model. Learning-based methods are trained on pairs of point clouds and building models. PolyGNN \cite{chen2024polygnn} classifies the polyhedra bounded by detected planes as inside or outside. Point2Building \cite{liu2024point2building} generates the vertices and faces of a mesh autoregressively. And BWFormer  \cite{liu2025bwformer} builds a wireframe from corners detected on a height map. They depend on their training data \cite{chen2024polygnn,liu2024point2building}. This paper takes the LoD2 model as given and builds it with roofer, the released implementation of 3DBAG \cite{roofer}
(Sec.~\ref{sec:lod2}).

\paragraph{LoD3 from laser scanning and multi-source conflicts.}
Scan2LoD3 \cite{wysocki2023scan2lod3} casts laser rays against the LoD2 model, marks where rays pass through a wall as conflicts, and fuses this evidence with point-cloud and image segmentation in a Bayesian network. CM2LoD3 \cite{hanke2025cm2lod3} learns to segment such conflict maps from synthetic data and fuses them with image segmentation. Both need terrestrial or mobile laser scans, which are not used here. Scan2LoD3 \cite{wysocki2023scan2lod3} reports detection rates both over all openings and over the openings the laser measured.

\paragraph{Fa\c{c}ade openings from images on existing models.}
Xia et al. \cite{xia2025enriching} project LoD2 walls into oblique aerial images, correct a systematic projection offset with a regression fitted on manually annotated fa\c{c}ades, detect openings with Mask R-CNN on the rectified views, regularise them in rows and columns, and insert them as recessed openings into the model. They evaluate the detector by average precision and check the final models with val3dity, but do not compare the 3D openings with reference openings. Kim et al. \cite{kim2025automated} synthesise one near-orthographic fa\c{c}ade image per wall from oblique UAV images and detect windows once on it with YOLOv5. Otepka et al. \cite{otepka2026comparison} compare zero-shot Grounding DINO with SAM2 on oblique aerial images and on fa\c{c}ade orthophotos against a trained segmentation network, with pixel scores in image space. The zero-shot detector on the fa\c{c}ade orthophotos scores best, ahead of the same detector on the oblique images and of the trained network, and steeper views detect more windows but hide more of the lower storeys behind buildings in front. Texture2LoD3 \cite{tang2025texture2lod3} rectifies street-level panoramas onto low-LoD walls and evaluates the segmentation of the resulting textures. SI3FP \cite{yu2025si3fp} turns street-level panoramas or hand-held photographs into fa\c{c}ade orthophotos, keeps only windows detected in at least two images and reports window F1 both on fa\c{c}ades with predictions and on all fa\c{c}ades . Deblock et al. \cite{deblock2025cityjson} detect openings with zero-shot Grounding DINO in mobile-mapping panoramas, project them onto LoD2 walls and keep clusters of at least two detections. These methods share the detect--rectify--project route and differ in sensor, detector and fusion rule; none has a step that revisits what the detector missed.
The regularisation of detected openings in rows and columns draws on the long use of regularity priors in fa\c{c}ade parsing of single rectified images: Cohen et al. \cite{cohen2014facade} impose hard constraints, such as common vertical limits for the elements of a row, on per-pixel classifier scores and solve the labelling by dynamic programming, and DeepFacade \cite{liu2017deepfacade} adds a loss that rewards symmetric objects to a segmentation network. In this work, such a prior acts on openings fused from several views and placed on the LoD2 wall in metres.

\paragraph{Multimodal models and agents in building reconstruction.}
SVI2LoD3 \cite{kanna2026svi2lod3} segments windows and doors in volunteered street-view images with SAM~3 and lets an LLM agent correct the masks; the agent outputs opening coordinates, which expert code maps onto the matched LoD2 walls. Its quantitative evaluation is on 2D masks of a fa\c{c}ade image dataset, with the
segmentation and the corrected masks scored by different measures. AstraLOD3 \cite{pantojarosero2026astralod3} uses a general multimodal model to reconstruct whole LoD3 buildings from images and SfM points by writing modelling code in Blender. ARCH3D \cite{cui2026arch3d} gives an agent semantically labelled dense point clouds and a fixed refinement procedure. Both evaluate consistency with the input images and point clouds rather than accuracy against independent 3D ground truth \cite{pantojarosero2026astralod3,cui2026arch3d}. Pano2BIM \cite{castanomolina2026pano2bim}, for indoor as-built BIM, restricts the model to pixel readings and labels and computes positions with tools. The review proposed here is closest in principle to Pano2BIM, but applied to fa\c{c}ade openings of a given LoD2 model. the MLLM changes the fused openings of a detector on a whole building by typed edits, and its effect is measured against LoD3 ground truth with and without the review.

\paragraph{Benchmarks and evaluation of LoD3 openings.}
TUM2TWIN \cite{wysocki2026tum2twin} provides co-registered point clouds, images and LoD1--LoD3 building models of a university campus. GT-LOD3 \cite{kim2026gtlod3} pairs UAV data with LoD3 models, its TUM part being the TUM2TWIN data, and defines a protocol that rasterises openings on the wall plane and matches instances one-to-one by IoU. Its scores are reported on a few hand-picked fa\c{c}ades and averaged over fa\c{c}ades. 


\section{Method}
\label{sec:method}

\label{sec:overview}
\begin{figure}[t]
  \centering
  \includegraphics[width=\linewidth]{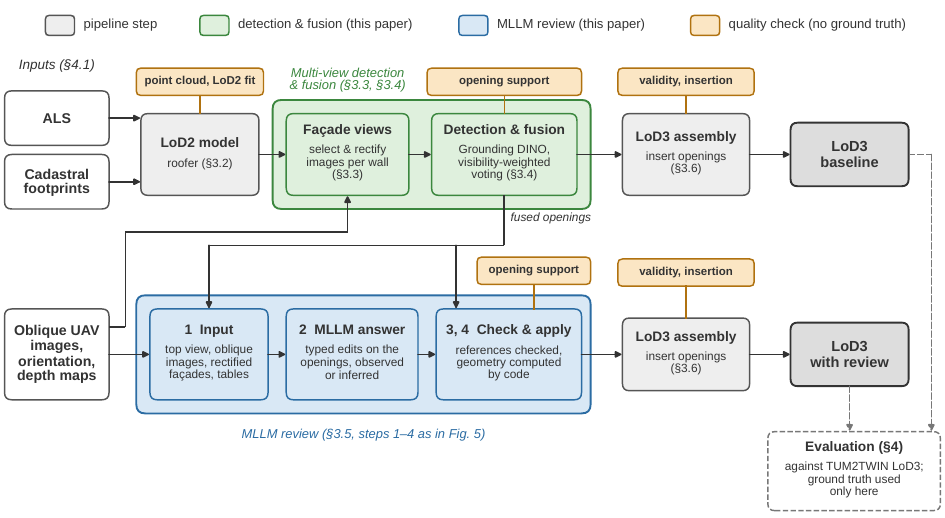}
  \caption{Pipeline. The baseline (top row) reconstructs a LoD2 model, renders rectified views of its walls, detects and fuses openings and inserts them into the model. The variant with review (bottom row) passes the   fused openings through the MLLM review before insertion, in the four steps of Fig.~\ref{fig:review} (1--4). Quality checks measure intermediate results without ground truth; the ground truth is read only by the evaluation. \note{Section numbers and the reference to Fig. 5 inside the figure are fixed text (figures/src/pipeline.py).}}
  \label{fig:pipeline}
\end{figure}
This paper generates LoD3 model containing windows and doors. Fig.~\ref{fig:pipeline} shows the pipeline. Its inputs are an airborne laser scanning (ALS) point cloud classified into building and ground points, building footprints, and oblique images with known orientation and depth maps. Sec.~\ref{sec:data-inputs} describes the data used in this paper. It reconstructs a LoD2 model from ALS and footprints (Sec.~\ref{sec:lod2}), resample rectified views of its walls from the oblique images (Sec.~\ref{sec:views}), detects openings in these views and in their original images and fuses them on the walls (Sec.~\ref{sec:detect}), and then inserts them into the LoD2 model (Sec.~\ref{sec:lod3}). The variant with review adds the MLLM review between fusion and insertion (Sec.~\ref{sec:review}). The baseline follows the image-based route of earlier work; the contributions of this paper are the fusion of the
detections over the views (Sec.~\ref{sec:detect}), the review  (Sec.~\ref{sec:review}) and the way both variants are evaluated (Sec.~\ref{sec:eval}).

Several steps are followed by a \emph{quality check} that uses no ground truth. It measures a property of the intermediate result, such as how much of a wall the images show, and compares it with a fixed threshold. A failing check either stops the steps that depend on the result or marks the building and lets it continue; no building is removed because of a check. A stopping check that fails, or cannot be judged, can be waived by a person, who records name and reason; the outcomes and waivers on the evaluated buildings are reported in Appendix~\ref{app:checks}. \tbd{When each threshold was set relative to the results (appendix); e.g. the thresholds of the opening-support check were set before any value of the check was computed, but after opening scores against the ground truth had been seen.}

\subsection{Input LoD2 model}
\label{sec:lod2}
The LoD2 model is generated with roofer \cite{peters2022roofer} using ALS and cadastral footprints as input. The two types of input data are
widely accessible, and Sec.~\ref{sec:data-inputs} gives the sources in the study area of this paper. LoD2 reconstruction from ALS and cadastral footprint is mature:
the same reconstruction runs for all 10 million buildings of the Netherlands from the national ALS and building register \cite{peters2022roofer}. For each
building, the ALS points of the building and of a ground ring around it are prepared, compared with the footprint, and the \emph{point-cloud check} tests the ground points, the roof point density, the shift between
footprint and points, and the roof coverage.

A fixed, reproducibly drawn sample of \ev{E40}{0.1} of the building points is held out as check points. roofer \cite{roofer,peters2022roofer} reconstructs a LoD2.2 model from the remaining points and the footprint with its default parameters (complexity factor \ev{E39}{0.888}), and the \emph{LoD2-fit check} measures the vertical residuals of the check points against the roof faces and the share of the roof supported by points. roofer extrudes the walls from the footprint, so the walls lie on the footprint and the model has no roof overhangs \cite{peters2022roofer}. The outcomes of the two checks are reported in Appendix~\ref{app:checks}.

\subsection{Fa\c{c}ade views}
\label{sec:views}
\begin{figure}[t]
  \centering
  \includegraphics[width=\linewidth]{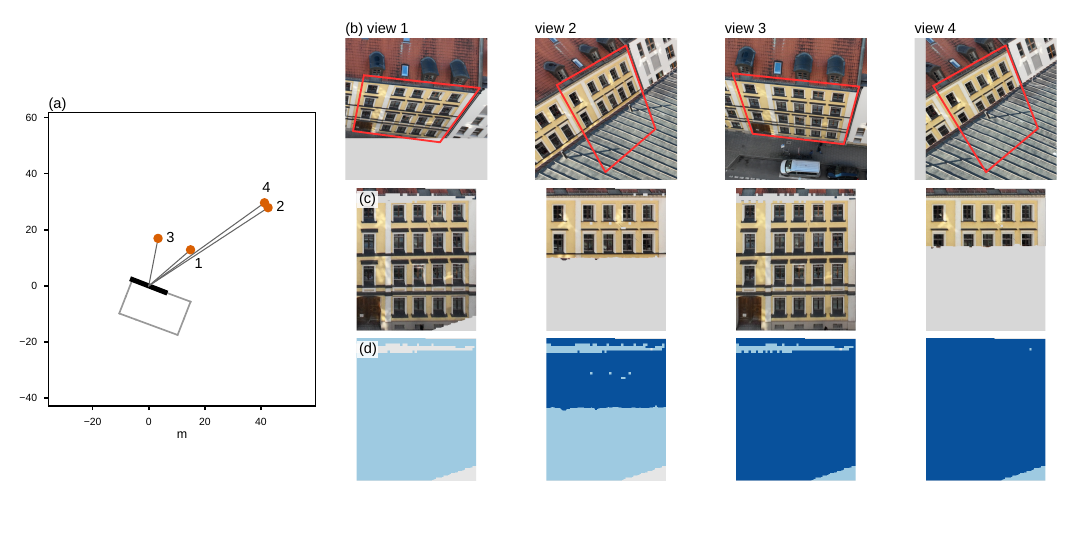}
  \caption{View selection for one wall with a single segment; the views are numbered in the order of selection. (a) Plan of the building with the wall (black) and the camera positions. (b) The oblique images with the outline of the wall (red); grey: outside the image frame. (c) The views rectified onto the wall plane; grey: outside the validity mask. (d) Wall cells seen by none (grey), one (light blue) or at least two (dark blue) of the views selected so far. The gains of the four views (Eq.~\eqref{eq:gain}) are \ev{E355}{69.9}, \ev{E356}{46.5}, \ev{E357}{15.3} and \ev{E358}{12.7}~m\textsuperscript{2}; they are weighted by view quality, so they do not follow the area in (d) alone. In views 2 and 4 the roof of the building in front hides the lower storeys, which view 3 sees again. \note{Building 4907507 (development), wall 4907507-0\_s0\_1, prun 20261130T210050Z-3f4676; the views output is identical (same hash 52b61cc4\ldots) in facade.views run 216b659f13602f798b5f of the current prun 20261207T230900Z-dfad96 (checked 2026-12-08); chosen by the author on 2026-12-03 among the walls with one segment and four or five selected views, as a clear example (notes/figure-drafts/README.md); also used in Fig.~\ref{fig:detect}. Check view 3 for people before submission; credit TUM2TWIN, CC BY 4.0.}}
  \label{fig:views}
\end{figure}
The detector Grounding-DINO\cite{liu2024groundingdino} works on rectified views of the walls and on the original images of these views, so the selection of the
views decides what the detector can see. Views are selected per wall from all oriented images (Fig.~\ref{fig:views}). Algorithm~\ref{alg:views} gives the detail of the selection. The walls are cut into segments, every image is scored on the cells of every segment. Then views are added to a segment one at a time until its cells are seen well twice. The details of the view selection and rectification are explained as follows.

\begin{algorithm}[t]
\caption{View selection for the walls of one building}
\label{alg:views}
\begin{algorithmic}[1]
\Require LoD2 model; oriented images with depth maps
\Ensure selected views $\mathcal{V}_s$ for each wall segment $s$
\State\label{ln:walls} $\mathcal{W} \gets$ near-vertical surfaces of the LoD2 model, small strips merged, small walls removed
\State\label{ln:segs} $\mathcal{S} \gets$ overlapping segments of the walls in $\mathcal{W}$
\State\label{ln:images} $\mathcal{I} \gets$ images with at least $n_{\min}$ tie-point observations
\ForAll{$s \in \mathcal{S}$} \Comment{each segment}
  \State $\mathcal{C} \gets$ grid cells of $s$ inside the wall polygon; \quad $\mathcal{K} \gets \emptyset$
  \ForAll{$i \in \mathcal{I}$} \Comment{scoring: each image}
    \ForAll{$c \in \mathcal{C}$} \Comment{each cell of $s$}
      \State $q_{ic} \gets$ quality of cell $c$ in image $i$ (Eq.~\eqref{eq:quality}), $0$ if $c$ is not usable in $i$
    \EndFor
    \If{the usable cells of $i$ are large enough and contain a compact patch}
      \State $\mathcal{K} \gets \mathcal{K} \cup \{i\}$
    \EndIf
  \EndFor
  \State\label{ln:keep} keep in $\mathcal{K}$ the $K$ images with the largest $\sum_c q_{ic}$
  \State\label{ln:init} $\mathcal{V}_s \gets \emptyset$; \quad $b_{1,c}, b_{2,c} \gets 0$ for all $c \in \mathcal{C}$ \Comment{greedy selection}
  \While{$\mathcal{K} \neq \emptyset$ \textbf{and} $|\mathcal{V}_s| < N$}
    \State $i^\ast \gets \arg\max_{i \in \mathcal{K}} G_i$ \Comment{gain, Eq.~\eqref{eq:gain}}
    \State \textbf{if} $G_{i^\ast} < G_{\min}$ \textbf{then break} \Comment{no image improves the cells enough}
    \State move $i^\ast$ from $\mathcal{K}$ to $\mathcal{V}_s$
    \State $b_{2,c} \gets \max(b_{2,c}, \min(b_{1,c}, q_{i^\ast c}))$, then $b_{1,c} \gets \max(b_{1,c}, q_{i^\ast c})$ for all $c$
    \State\label{ln:stop} \textbf{if} $b_{2,c} > 0$ for at least a share $\rho$ of the cells \textbf{then break}
  \EndWhile
\EndFor
\State \Return $\{\mathcal{V}_s\}$
\end{algorithmic}
\end{algorithm}

\emph{Walls and segments (lines~\ref{ln:walls}--\ref{ln:segs}).} The near-vertical surfaces of the LoD2 model are the walls. Walls smaller than
\ev{E10}{15}~m\textsuperscript{2} or narrower than \ev{E11}{3}~m, such as pilasters and shallow steps, are merged into
the adjacent fa\c{c}ade when their orientation differs by at most \ev{E12}{10}\textdegree, their offset in depth and in
plan is at most \ev{E13}{0.5}~m, and the merged strips together reach the minimum area; otherwise they get no views.
Walls longer than \ev{E14}{15}~m are split into segments of equal length, each extended by \ev{E15}{1.5}~m into its
neighbours; segments below \ev{E348}{4}~m\textsuperscript{2} are left out.

\emph{Scoring (lines~\ref{ln:images}--\ref{ln:keep}).} Images with fewer than $n_{\min}$ tie-point observations are not used, because they may be oriented poorly. Each segment is divided into cells of \ev{E16}{0.25}~m. A cell is \emph{usable} in an image if it passes three tests:
\begin{itemize}
  \item \emph{Geometry}: it lies in front of the camera and inside the frame, and the angle $\alpha$ between the wall
  normal and the viewing ray is at most \ev{E17}{70}\textdegree.
  \item \emph{Occlusion}: the depth map shows nothing more than \ev{E353}{0.5}~m in front of it.
  \item \emph{Agreement}: in its block of \ev{E351}{2}~m, at least a share of \ev{E352}{0.4} of the visible cells with
  depth lie between \ev{E353}{0.5}~m in front of and \ev{E354}{1.5}~m behind the wall plane, the latter allowing for
  window reveals; a block with too little depth is accepted if the whole segment passes this test.
\end{itemize}
The quality of a usable cell $c$ in image $i$ is
\begin{equation}
\label{eq:quality}
q_{ic} = \cos\alpha_{ic} \cdot \min\bigl(1,\, g_0 / \mathrm{GSD}_{ic}\bigr),
\end{equation}
where $\alpha_{ic}$ is the angle between the wall normal and the viewing ray and $\mathrm{GSD}_{ic}$ the ground sampling distance of the image on the cell; it is high for frontal views and for a resolution of $g_0$ or finer, and zero for a cell that is not usable. An image is a candidate if its usable cells cover at least
\ev{E348}{4}~m\textsuperscript{2} and contain a square of \ev{E349}{1.5}~m; at most $K$ candidates, those with the largest sum of $q_{ic}$, are kept. The parameters $n_{\min}$, $g_0$ and $K$ were set to \ev{E18}{2000},
\ev{E19}{0.02}~m and \ev{E350}{60} in this paper. A good view thus shows a cell unobstructed, nearly frontally and in sufficient detail. In a frontal view, openings are least foreshortened, and their recess behind the wall plane causes the smallest displacement (Sec.~\ref{sec:detect}). The resolution term is capped at $g_0$, so that detail beyond the required resolution is not rewarded at the expense of the viewing angle. Because the two factors are multiplied, a high resolution cannot compensate for an oblique angle, nor a frontal angle for a coarse resolution.

\emph{Greedy selection (lines~\ref{ln:init}--\ref{ln:stop}).} Let $b_{1,c}$ and $b_{2,c}$ be the best and second-best quality of cell $c$ among the
views selected so far. With the cell area $a$, the gain of adding image $i$ is
\begin{equation}
\label{eq:gain}
G_i = a \sum_{c \in \mathcal{C}} \Bigl[ \bigl(\max(b_{1,c}, q_{ic}) - b_{1,c}\bigr)
      + w \bigl(\max(b_{2,c}, \min(b_{1,c}, q_{ic})) - b_{2,c}\bigr) \Bigr],
\qquad w = \ev{E22}{0.5}.
\end{equation}
The first term rewards a better best view of a cell, the second a better second view. Selection stops after $N = \ev{E20}{8}$ views, when a share $\rho = \ev{E21}{0.95}$ of the cells is seen twice, or when the largest gain is below
$G_{\min} = \ev{E347}{0.5}$~m\textsuperscript{2}. Selecting per cell rather than
per wall has two effects. A wall partly hidden in one image gets further images for exactly the hidden part, and long walls are covered piece by piece. Asking for a second good view of each cell gives the fusion (Sec.~\ref{sec:detect}) independent evidence to vote on, which a single image per wall, or one image
synthesised from several \cite{kim2025automated}, does not provide.

\emph{Rectification.} Each selected image is resampled onto the wall plane at \ev{E23}{0.04}~m per pixel. A validity mask keeps the pixels inside the wall polygon and the frame, not occluded (depth more than \ev{E24}{1.0}~m in front of the wall counts as occluded) and in a usable cell.

\subsection{Opening detection and multi-view fusion}
\label{sec:detect}
\begin{figure}[t]
  \centering
  \includegraphics[width=\linewidth]{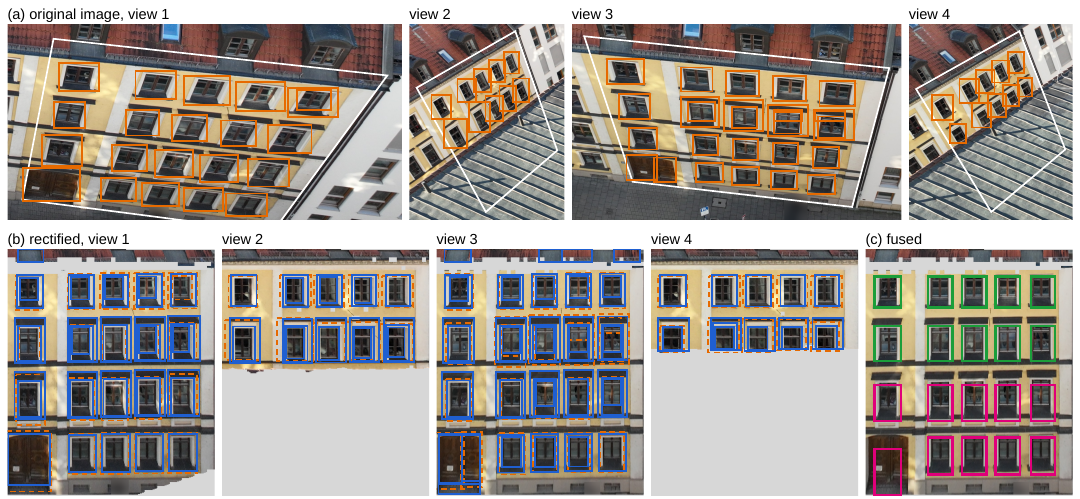}
  \caption{Detection and fusion on the wall of Fig.~\ref{fig:views}. (a) Detections of Grounding DINO on the original images of the four selected views (orange), cropped to the wall (outline white); only the boxes kept for this wall are drawn. In views 2 and 4 the roof of the building in front hides the lower storeys. (b) The rectified views with their detections (blue) and the boxes of (a) mapped onto the wall (orange, dashed), as detected, before the parallax correction; grey: outside the validity mask. (c) Fused openings on view 3. The openings of the upper two storeys are seen and detected by all four views (green), those of the lower two storeys only by views 1 and 3 (magenta); views 2 and 4 do not see the lower storeys and do not vote there. The entrance at the bottom left becomes a door reaching the ground (door rule); the basement grilles are not detected. People in the images are blurred. 
  }
  \label{fig:detect}
\end{figure}
Openings are detected on every selected view of a wall and then fused into one list per wall. Algorithm~\ref{alg:fusion} gives the steps and Fig.~\ref{fig:detect} shows them on the wall of Fig.~\ref{fig:views}.
Two ideas carry the fusion: every box is first corrected for the parallax of its own view, and a view then votes only on the parts of the wall that it sees. Regularisation, gap filling and a door rule follow.

\begin{algorithm}[t]
\caption{Detection and fusion of the openings of one wall}
\label{alg:fusion}
\begin{algorithmic}[1]
\Require views $\mathcal{V}$ of the wall with validity masks and qualities $q_v$; original images
\Ensure fused openings $\mathcal{O}$
\ForAll{$v \in \mathcal{V}$} \Comment{detection}
  \State\label{ln:detect} detect boxes on the rectified view $v$ and on its original image
  \State\label{ln:filter} map all boxes to wall coordinates; drop implausible or badly visible ones
  \State\label{ln:parallax} shift each box by the parallax of view $v$, measured with its depth map \Comment{parallax}
\EndFor
\State\label{ln:cluster} cluster the boxes of all views greedily by IoU, highest score first \Comment{voting}
\ForAll{clusters $k$}
  \State\label{ln:box} $B_k \gets$ weighted median of the boxes in $k$
  \State\label{ln:see} $\mathcal{V}_k \gets$ views that see $B_k$
  \State\label{ln:vote} $S_k \gets$ support of $k$ from the views in $\mathcal{V}_k$ (Eq.~\eqref{eq:support})
  \State\label{ln:class} $c_k \gets$ door if more than half of the boxes in $k$ are doors, else window
\EndFor
\State\label{ln:keep2} $\mathcal{O} \gets \{B_k : S_k \geq S_{\min}\}$
\State\label{ln:reg} align rows and columns of $\mathcal{O}$; merge overlapping boxes \Comment{regularisation}
\State\label{ln:gap} fill gaps in regular rows of windows
\State\label{ln:door} apply the door rule; drop openings outside the wall polygon
\State \Return $\mathcal{O}$
\end{algorithmic}
\end{algorithm}

\emph{Detection (lines~\ref{ln:detect}--\ref{ln:filter}, Fig.~\ref{fig:detect}a--b).} The detector employed here is Grounding DINO \cite{liu2024groundingdino}, which is zero-shot and open-set. Other open-vocabulary detectors, such as GLIP \cite{li2022glip}, OWL-ViT\cite{minderer2022owlvit} or YOLO-World \cite{cheng2024yoloworld}, could take its place. It is prompted with ``window . door .'', with box threshold \ev{E25}{0.25} and text threshold \ev{E26}{0.2}. It runs on the rectified view (upscaled) and on the original image (downscaled and tiled), whose boxes are mapped onto the wall plane. Boxes of implausible size, or with less than \ev{E360}{0.6} of their area inside the validity mask, are dropped.\footnote{Windows must be \ev{E375}{0.4}--\ev{E376}{4.0}~m wide and \ev{E377}{0.5}--\ev{E378}{4.0}~m high, doors \ev{E379}{0.7}--\ev{E380}{5.0}~m wide and \ev{E381}{1.6}--\ev{E382}{5.0}~m high; in addition, the area of a box must not exceed a share of \ev{E383}{0.25} of the area of the rectified view.} Fig.~\ref{fig:detect}b shows why fusion is needed: the same window has several, often nested, boxes, and two views do not see the lower storeys.

\emph{Parallax correction (line~\ref{ln:parallax}).} Windows and doors are recessed behind the LoD2 wall onto which the views are rectified, so in an oblique view they appear displaced, mostly upwards, and so do the boxes. The displacement differs between views, so it is removed per box before the views are combined. Points inside the box are projected from the wall plane into the original image, and its depth map gives the 3D point actually seen there; for points seen between \ev{E476}{$-0.3$} and \ev{E477}{0.6}~m behind the wall, the median in-plane offset between wall point and seen point is the displacement, and the box is shifted back by it. This range covers recessed openings and the wall around them, but excludes objects well in front of the wall, such as trees, and the interior behind the glass. A box with too few points in this range is not shifted. Unlike the systematic offset that Xia et al. \cite{xia2025enriching} correct with a regression on annotated fa\c{c}ades, this displacement differs between views and boxes and needs no annotation.

\emph{Visibility-weighted voting (lines~\ref{ln:cluster}--\ref{ln:keep2}).} A box joins the first cluster whose highest-scoring box it overlaps with an IoU of at least \ev{E27}{0.3}, or starts a new one. The box $B_k$ of a cluster is the median of its rectified-view boxes, weighted by view quality and score; boxes from original images are used only
if there are no others. A view \emph{sees} $B_k$ if it detected it or if its validity mask covers at least
\ev{E30}{0.8} of it. The support of the cluster is
\begin{equation}
\label{eq:support}
S_k = \frac{\sum_{v \in \mathcal{V}_k} q_v\, e_{kv}}{\sum_{v \in \mathcal{V}_k} q_v},
\qquad
e_{kv} = \max\bigl(s^{\mathrm{rect}}_{kv},\, \lambda\, s^{\mathrm{img}}_{kv}\bigr),
\qquad \lambda = \ev{E29}{0.5},
\end{equation}
where $q_v$ is the mean of the cell qualities $q_{ic}$ (Eq.~\eqref{eq:quality}) of view $v$ over its usable cells.
The scores are the confidences that the detector outputs with its boxes: $s^{\mathrm{rect}}_{kv}$ is the highest
confidence among the boxes of cluster $k$ detected on the rectified view $v$, and $s^{\mathrm{img}}_{kv}$ the highest among those detected on the original image of $v$; each is zero if view $v$ has no box in the cluster. Clusters with $S_k \geq S_{\min} = \ev{E28}{0.25}$ are kept. Since $S_k$ is the quality-weighted mean confidence over the views that see the place, the threshold removes boxes found in only one of many such views, which are likely false detections, but keeps an opening that few views see if these views detect it. A view that sees a place and finds nothing thus votes against an opening there, while a view that does not see it does not vote. The class of a cluster is door if more than half of its boxes are doors, and window otherwise. In Fig.~\ref{fig:detect}, views 2 and 4 do not count against the windows of the lower storeys, which views 1 and 3 detect.

\emph{Regularisation, gap filling and door rule (lines~\ref{ln:reg}--\ref{ln:door}).} Boxes whose centres lie within \ev{E31}{0.5}~m in height form a
row with a common bottom and top, and boxes within \ev{E32}{0.35}~m horizontally form a column with a common centre and
width; of boxes that then overlap with an IoU of at least \ev{E359}{0.2}, the one with the highest support is kept.
In regular rows of windows, gaps of whole multiples of the spacing are filled where the image patch
correlates with the mean patch of the row (normalised cross-correlation at least \ev{E33}{0.5}). Finally, an
opening whose bottom is within \ev{E34}{0.6}~m of the wall bottom and whose top is at least \ev{E35}{1.8}~m above it
becomes a door reaching the wall bottom; every other opening is a window. Openings must lie inside the wall polygon. The effect of each of the three steps is measured in
Sec.~\ref{sec:exp-ablation}.
The alignment makes the result regular, but it can also introduce errors. The result is called the \emph{fused openings}; they are the output of the baseline before insertion.

The \emph{opening-support check} tests whether the openings of a building are supported by the images. It measures
the share of the wall area (cells of \ev{E41}{0.25}~m) covered by the validity mask of at least one view
(view coverage, threshold \ev{E8}{0.5}), and the share of openings detected in at least \ev{E42}{2} views
(multi-view fraction, threshold \ev{E9}{0.7}); filled gaps count as single-view. A failing building is marked
and continues.

\subsection{MLLM review of openings}
\label{sec:review}
\begin{figure}[H]
  \centering
  \includegraphics[width=\linewidth]{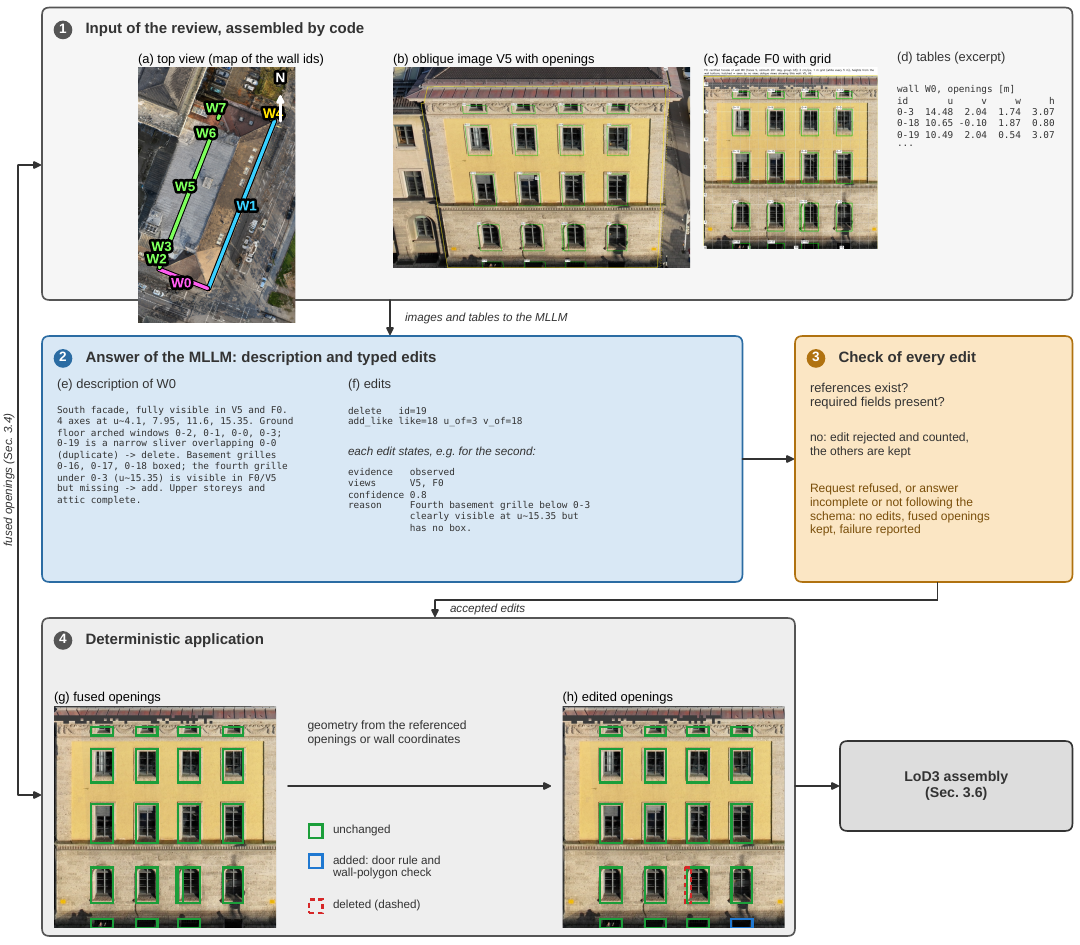}
  \caption{The four steps of the MLLM review, on the south fa\c{c}ade of building 4906981 (wall W0, selected fa\c{c}ade D11; first review). Step~1, input: (a) top view, here a true orthophoto, as a map of the wall ids (redrawn larger), (b) an oblique image with the fused openings, (c) the rectified fa\c{c}ade with its metric grid and the opening ids, (d) rows of the opening table (left edge $u$, bottom $v$, width $w$, height $h$). Step~2: the model's (e) description and (f) typed edits for this wall; \texttt{id}, \texttt{like}, \texttt{u\_of} and \texttt{v\_of} refer to openings of this wall by number. Steps~3--4: the edits are checked and applied to (g) the fused openings, giving (h) the edited openings: unchanged (green), deleted (red, dashed), added (blue). The duplicate box 0-19 on window 0-0 is deleted, and the fourth basement grille, missed by the detector, is added under window 0-3 with the size of grille 0-18; true positives rise from \ev{E301}{19} to \ev{E304}{20} of \ev{E303}{20}, with \ev{E302}{19} and \ev{E305}{20} predictions, and the three reviews make the same two edits. \note{Building 4906981 (development), wall 4906981-0\_s0\_1 = D11, prun 20261207T230900Z-dfad96 (openings.vlm run of node vlm, review 1, prompt v4), drawn 2026-12-08 by notes/figure-drafts/src/fig\_review\_flow.py (arguments: outputs, 4906981, 0, V5); wall chosen as a selected fa\c{c}ade of tier good, reviewed in one request, on which the three reviews make the same edits of two types (notes/figure-drafts/README.md). The previous version (4907507 W0, prompt v3, before the parallax correction) is in figures/drafts/archive\_2026-12-08\_pre\_parallax. Section numbers inside the figure (3.4, 3.6) are fixed text; step 5 (opening-support check) removed from the drawing on 2026-12-08. Check (b) and (g)--(h) for people before submission; credit TUM2TWIN, CC BY 4.0.}}
  \label{fig:review}
\end{figure}

The detector searches each wall separately, in the views selected for it, and the fusion can only keep or drop what was
detected, apart from gaps filled in regular rows. The review looks at the original images of the whole building and edits the fused openings, in four steps
(Fig.~\ref{fig:review}): the input is assembled (step~1), the MLLM answers with typed edits (step~2), and the edits are
checked (step~3) and applied (step~4) by code.
Only step~2 uses the MLLM, in one or more requests (\emph{Calls} below); all other steps are deterministic code.

\emph{Step 1: input.} For each building, the input of the review is assembled deterministically (Fig.~\ref{fig:review}a--d):
\begin{itemize}
  \item a \emph{top view}: a near-vertical image of the building, or a true orthophoto from the photogrammetric point
  cloud where no single image covers it, annotated with the wall ids;
  \item per fa\c{c}ade orientation, the best \emph{oblique images}, cropped to the building, each once clean and once
  annotated with the parts of the LoD2 walls that the building itself and its neighbours (from a model of the
  surroundings) leave visible, hatching where the depth map shows something else in front of the wall, and the fused
  openings;
  \item for each wall, the \emph{rectified fa\c{c}ade} at \ev{E36}{0.02}~m per pixel, once clean and once annotated with a metric grid and the fused openings with their ids;
  \item \emph{tables} of the walls and of the fused openings, with their sizes and positions in metres.
\end{itemize}
The top view serves only as a map: it relates the wall ids in the other images and tables to each other and to the neighbouring buildings. 

\emph{Step 2: typed edits.} The model (Fig.~\ref{fig:review}e--f) first describes the building (plan shape, storeys, the storey lines common to the
building) and then each wall: its visibility, its rows of openings, and a list of edits of two classes:
\begin{itemize}
  \item \emph{Instance-level edits} remove, change or add individual openings: \texttt{delete} (remove a false
  opening), \texttt{class} (window $\leftrightarrow$ door), \texttt{merge} (several openings are one),
  \texttt{resize\_like} (give an opening the size of another), \texttt{add\_like} (add an opening with the size and
  class of one opening, centred under a second and spanning the height of a third, as for the basement grille in
  Fig.~\ref{fig:review}f) and \texttt{add\_rel} (add an
  opening whose width and height the model reads in metres from the grid of the rectified fa\c{c}ade, centred on an
  existing opening or at a position in metres). Existing
  openings are referred to by their ids.
  \item \emph{Group-level edits} add a whole row of openings of one type and size: \texttt{add\_row}, whose centres,
  width and height the model reads in metres from the grid, for a wall or storey without openings to refer to.
\end{itemize}
The prompt defines an opening as a hole in the wall closed by glass, a frame, a door leaf or a grille, basement windows and grilles included, and excludes open arcades and passages, loggias, blind windows and objects in front of the
fa\c{c}ade (Appendix~\ref{app:prompt}). The prompt asks to use \texttt{add\_rel} and \texttt{add\_row} only where there is no opening of the same row to
refer to, which the code does not check. Every edit states whether the opening is observed or inferred, the views it relies on, a confidence and a reason. The
prompt restricts inferred openings to hidden or unseen parts of a regular fa\c{c}ade and forbids filling visible blank wall. The model never gives image coordinates or 3D geometry; only \texttt{add\_rel} and \texttt{add\_row} carry
positions and sizes in metres on the wall. The prompt and the output schema are the same for all buildings.

\emph{Why typed edits.} The model could instead be asked to draw the openings itself, as in earlier work that lets it return opening coordinates \cite{kanna2026svi2lod3} or build the model \cite{pantojarosero2026astralod3,cui2026arch3d}. Typed edits on the fused openings have three advantages. Each edit can be checked before it is applied, by its references and its fields, and rejected without affecting the others. Each edit can be traced afterwards to the evidence and the reason the model gave, and to its effect on the result (Sec.~\ref{sec:exp-edits}). And the 3D geometry is always computed by the same code as for the fused openings and passes the same insertion and validity checks (Sec.~\ref{sec:lod3}); where an edit refers to existing openings, the new opening also takes over their measured size and row.

\emph{Step 3: checking.} Edits whose references do not exist, or that lack required fields, are rejected and counted. If the model refuses a request or its answer is incomplete or does not follow the schema, the request contributes no edits, so the walls it covers keep their fused openings; such failures are reported.

\emph{Step 4: applying.} The accepted edits are applied by deterministic code to the unmodified opening list of each wall: the
geometry of every added or changed opening is computed from the referenced openings or from the given wall
coordinates, and new openings pass the same door rule and wall-polygon check as the fused openings. A class change to
door is taken as the model's decision: the opening is extended to the wall bottom without the door rule. The
regularisation and gap filling of the fusion are not repeated after the edits.
The result is called the \emph{edited openings} (Fig.~\ref{fig:review}g--h). They are inserted into the model
(Sec.~\ref{sec:lod3}); the opening-support check is applied to them as to the fused openings and only marks the building
(Appendix~\ref{app:checks}), and the model does not score its own result.

\emph{Calls.} A building with few walls and images whose windows are large enough in the oblique images is reviewed in one request. Other
buildings are reviewed in two stages: a first request, with the top view and the best oblique image of each fa\c{c}ade
orientation, describes the building and its walls but may not propose edits; then one request per fa\c{c}ade
orientation receives this description as text, with the images of its walls at full package resolution, and returns the
edits. The requests share no conversation beyond this text, the model uses no tools, and it is not shown the edited
result. Appendix~\ref{app:requests} gives the thresholds. The model is not deterministic: the same request can give
different edits (Sec.~\ref{sec:limitations}). The model and its settings are given in Sec.~\ref{sec:exp-setup}.

\subsection{LoD3 assembly and validity}
\label{sec:lod3}
The openings are inserted into the LoD2 model as holes in the wall surfaces, with Window and Door surfaces
recessed by \ev{E38}{0.12}~m and connected to the wall by reveal surfaces; the new surfaces are children of their
WallSurface. The recess depth is the same fixed value for all openings: the depths that the parallax correction reads
from the depth maps (Sec.~\ref{sec:detect}) are used only to shift the boxes, not to set the recess of each opening. An opening that reaches the wall edge becomes a notch in the outer ring with its Window or Door in the
wall plane; overlapping openings and openings outside the wall are skipped and
counted.

Three quality checks test the result. In the \emph{validity check}, val3dity \cite{ledoux2018val3dity} must
report \ev{E893}{no} error and every Window and Door must belong to the surface it was cut into. In the \emph{closedness
check}, every edge of the model must lie in two faces or on another face, so that the length of open edges is
\ev{E886}{0}. In the \emph{insertion check}, at most \ev{E275}{0.1} of the openings may be skipped. Failure of any of
these checks marks the building; as no later step depends on them, the building is kept.

\section{Data and evaluation protocol}
\label{sec:data}
\label{sec:eval}

\subsection{Data}
\label{sec:data-inputs}
\emph{Inputs.} The study area is the city campus of the Technical University of Munich, covered by the TUM2TWIN
benchmark \cite{wysocki2026tum2twin}. The ALS is the open survey of the Bavarian agency (LDBV), with a mean density of \ev{E996}{21} points per m\textsuperscript{2} in the tiles used and classes for buildings and ground. The building footprints are the cadastral outlines, taken from the official LoD2 model distributed with TUM2TWIN. The oblique images are the UAV images of TUM2TWIN, with a mean ground sampling distance of \ev{E6}{1.6}~cm \cite{wysocki2026tum2twin}. The input consists of the \ev{E2}{960} registered UAV images, undistorted, with their orientation and depth maps computed using COLMAP \cite{schoenberger2016sfm,schoenberger2016mvs}, with the lens distortion fixed to the calibration provided with the dataset. The aerial triangulation is georeferenced by the RTK camera positions and then registered to the ALS by a 3D shift\tbd{size of the shift, from the earlier processing (owner)}. 
As context for the review, the official LoD2 tiles around the buildings show which parts of the walls are hidden by neighbours, the depth maps show other objects in front of the walls, and a photogrammetric point cloud of the same processing gives a top view where no single image covers a building.

\label{sec:data-gt}
\emph{Ground truth.} The ground truth are the LoD3 models of TUM2TWIN, available for \ev{E3}{27} buildings, which
are also the TUM part of GT-LOD3 \cite{kim2026gtlod3}. They were built on the official LoD2 models, with corrected
roof overhangs, openings and some building installations, modelling details larger than \ev{E7}{10}~cm
\cite{wysocki2026tum2twin}. Some of their fa\c{c}ades carry no openings although the images show windows
(Sec.~\ref{sec:gt-gaps}). The output of the method is LoD3 in the CityGML sense, a model with openings in its walls; in the scheme of \cite{biljecki2016lod} its roof is LoD2.2 and it has neither overhangs nor balconies. The ground truth is read only
by the evaluation.

\label{sec:data-buildings}
\emph{Buildings.} Of the \ev{E3}{27} buildings, \ev{E1}{12} were used to develop the method, its parameters and the
prompt of the review (development buildings), and \ev{E4}{15} were set aside as test buildings. \ev{E497}{Five} test
buildings were excluded because the images hardly cover them (view coverage of the opening-support check
\ev{E874}{0.07}--\ev{E875}{0.24}, against at least \ev{E876}{0.29} for those kept), and \ev{E498}{three} of the
remaining ten carry no selected fa\c{c}ade (Sec.~\ref{sec:eval-select}). The experiments therefore use
\ev{E483}{19} buildings: the \ev{E1}{12} development buildings and \ev{E486}{7} test buildings. 

\subsection{Opening instance matching}
\label{sec:eval-match}
Openings are counted per wall of the ground truth. Each wall surface of the ground-truth building contains windows and doors modeled on it. Each predicted opening is assigned to a ground-truth wall if the two are parallel ($|\mathbf{n}\cdot\mathbf{n}_\mathrm{gt}| \geq \ev{E278}{0.9}$) and its centre lies within \ev{E277}{0.6}~m of the
wall plane and inside the wall extent up to \ev{E279}{0.2}~m; the nearest plane wins, and unassigned openings are
counted separately. An opening on a wall that the input LoD2 model lacks thus counts as missed. On each ground-truth wall,
both sets are rasterised in the wall plane at \ev{E276}{0.05}~m, connected components are the instances, and instances are matched one-to-one by the Hungarian method on $1-\mathrm{IoU}$; a pair with $\mathrm{IoU} > \ev{E280}{0.5}$ is a true positive. Windows and doors are not distinguished, because the ground truth has too few doors for a separate score: only \ev{E496}{12} of the \ev{E485}{741} ground-truth instances on the selected fa\c{c}ades (Sec.~\ref{sec:eval-select}) are doors. Counts of true positives, predictions and ground-truth instances are summed over walls and buildings before precision, recall and F1 are computed.

The core of this protocol is that of GT-LOD3\cite{kim2026gtlod3}, but the number of selected walls, the assignment to walls, the raster and the aggregation differ, so the numbers reported here cannot be compared with the tables of that paper. The measures compare the
opening lists, fused or edited, not the LoD3 model built from them; losses at insertion are measured by the insertion
check (Sec.~\ref{sec:lod3}).

\emph{Measures.} The measures cover four aspects; precision, recall, F1 and the segmentation quality (SQ) are the main ones.
\begin{itemize}
  \item \emph{Detection: are the openings found?} Precision, recall and F1 at an IoU of \ev{E280}{0.5}, windows and doors not distinguished. The median F1 over fa\c{c}ades is given as a check against a few large fa\c{c}ades dominating the sums.
  \item \emph{Placement: do the matched openings fit in position and size?} SQ, the mean IoU of the true positives, and the detection counts of the same one-to-one assignment at IoU thresholds from \ev{E499}{0.3} to \ev{E499}{0.9} (Appendix~\ref{app:curve}). F1 and SQ are the recognition and the segmentation quality of the panoptic quality of \cite{kirillov2019panoptic}, whose product is not reported\footnote{Since the instances of a wall do not overlap, a match with IoU above \ev{E280}{0.5} is unique, and any one-to-one assignment gives the same true positives at that threshold \cite{kirillov2019panoptic}; the Hungarian method matters only at lower thresholds.}.
  \item \emph{Class: are windows and doors told apart?} Only the window/door confusion of the true positives is counted, an instance being a door if most of its cells are (Appendix~\ref{app:doors}).
  \item \emph{Reliability: is a difference between two variants more than chance?} Differences in F1 get a 95\,\% interval from a paired bootstrap over buildings (\ev{E500}{10\,000} resamples), since the fa\c{c}ades of one building are not independent. The variation between repeated reviews (Sec.~\ref{sec:exp-setup}) is reported separately from these intervals.
\end{itemize}
\note{b3d2 stage eval.openings\_gtwalls (docs/architecture.md, section 14, item on scoring per ground-truth wall); details of the GT-LOD3 code in notes/literature/kim2026gtlod3.md.}

\subsection{Coverage tiers and selected fa\c{c}ades}
\label{sec:eval-tiers}
\emph{Coverage tiers.} Each ground-truth wall gets a tier from the views the detector actually received, without
looking at any opening: its \emph{wall coverage} is the share of its \ev{E282}{0.25}m cells, excluding those below a neighbouring building, that fall inside the validity mask of at least one view of a parallel wall of the input LoD2 model
(Appendix~\ref{app:tiers}). The tiers are tested in this order:
\begin{itemize}
  \item \emph{attached}: walls shared with a neighbouring building, at least \ev{E283}{0.8} of the wall lying below
  the adjoining building;
  \item \emph{good}: wall coverage at least \ev{E288}{0.9};
  \item \emph{poor}: wall coverage below \ev{E289}{0.2}, including walls with no matching wall in the input model or no view;
  \item \emph{medium}: all other walls.
\end{itemize}
The tiers were fixed before any result per tier was computed.

\label{sec:eval-select}
\emph{Selected fa\c{c}ades.} Scores over all walls mix the errors of the method with three sources: 
\begin{itemize}
  \item ground-truth fa\c{c}ades without some or all of the openings the images show;
  \item ground-truth openings shifted as a whole against the images, so that correct detections count as a false
  positive and a false negative;
  \item walls that no image shows.
\end{itemize}
Openings are therefore scored only on fa\c{c}ades where the ground truth is complete except possibly in the plinth, its offset small, and the wall seen. \emph{Candidates} are the ground-truth walls with at least one opening in tier good or medium, \ev{E200}{55} in all. One reviewer judged each from a picture showing only the mosaic of the rectified views of the wall, the ground-truth openings and a scale bar, with no prediction. Since recessed content appears displaced in the rectified views (Sec.~\ref{sec:detect}), the mosaic was corrected for
this parallax pixel by pixel with the same depth maps and depth range as the predictions; the ground-truth openings were
drawn unchanged. A wall is selected if the ground-truth openings deviate from the visible ones by at most
\ev{E203}{0.2}~m, which bounds the offset between the ground truth and the images, and if every opening that the images
show clearly has a ground-truth opening. Walls whose plinth shows features that may be basement openings, but cannot be
told from the images with certainty and have no ground-truth opening, were selected as well; excluding them would have
left too few fa\c{c}ades. The ground truth of the selected fa\c{c}ades is therefore complete above the plinth, while in
the plinth it may lack openings or the features may be no openings at all.
\ev{E484}{32} fa\c{c}ades with \ev{E485}{741} ground-truth openings on \ev{E483}{19} buildings were selected
(Table~\ref{tab:selected}), \ev{E487}{26} of tier good and \ev{E488}{6} of tier medium: \ev{E489}{20} fa\c{c}ades with
\ev{E491}{526} openings on development buildings and \ev{E490}{12} with \ev{E492}{215} on test buildings. The list, the
reviewer, the date and the judgements were recorded and frozen before any score on the list was computed. 

\begin{table}[t]
  \centering
  \caption{The \ev{E484}{32} selected fa\c{c}ades, their buildings and coverage tiers. Prefix D: development building;
  C: test building (Sec.~\ref{sec:data-buildings}). The numbers are those of the \ev{E200}{55} candidates.}
  \label{tab:selected}
  \small
  \begin{tabular}{llllll}
    \toprule
    Fa\c{c}ade & Building & Tier & Fa\c{c}ade & Building & Tier \\
    \midrule
    C01 & 4906965 & good & D07 & 4906976 & good \\
    C02 & 4906970 & good & D10 & 4906981 & good \\
    C03 & 4906972 & good & D11 & 4906981 & good \\
    C04 & 4906972 & good & D12 & 4906981 & good \\
    C05 & 4906972 & good & D13 & 4907507 & good \\
    C06 & 4907514 & good & D14 & 4907515 & good \\
    C07 & 4907516 & good & D16 & 4907518 & good \\
    C08 & 4907517 & good & D17 & 4907518 & good \\
    C14 & 4906965 & medium & D18 & 4907518 & good \\
    C15 & 4907517 & medium & D19 & 4907520 & good \\
    C16 & 4959457 & medium & D22 & 4907521 & good \\
    C19 & 4959457 & medium & D23 & 4959322 & good \\
    D01 & 4906966 & good & D25 & 4959323 & good \\
    D04 & 4906976 & good & D27 & 4959462 & good \\
    D05 & 4906976 & good & D29 & 4907506 & medium \\
    D06 & 4906976 & good & D31 & 4907521 & medium \\
    \bottomrule
  \end{tabular}
\end{table}

\section{Experiments}
\label{sec:exp}
Sec.~\ref{sec:exp-setup} describes how the buildings were processed. Sec.~\ref{sec:exp-results} asks how many openings detection and fusion recover on the selected fa\c{c}ades and what the MLLM review adds to them, through which edits and at what cost, and what it adds on walls the selected views hardly cover. Sec.~\ref{sec:exp-analysis} asks which steps of the fusion matter and whether a detector with lower thresholds gives the same gain as the review. Sec.~\ref{sec:discussion} discusses the results.
\note{Restructured on 2026-12-10 (owner): setup; main results (openings, edits, cost, walls hardly covered); ablation
and a liberal baseline; discussion. The LoD3 models and quality checks moved to Appendix~\ref{app:checks}, the gallery
of LoD3 models to the setup. Earlier restructuring on 2026-12-08 (owner): 32 selected fa\c{c}ades, 12 development and 7
test buildings, prompt v4, three reviews, fusion ablation and liberal detector in the main text (RESEARCH.md,
Reporting). Values of the earlier version are in the stale ledger rows E198--E473.}
\subsection{Setup}
\label{sec:exp-setup}
\begin{figure}[H]
  \centering
  \includegraphics[width=\linewidth]{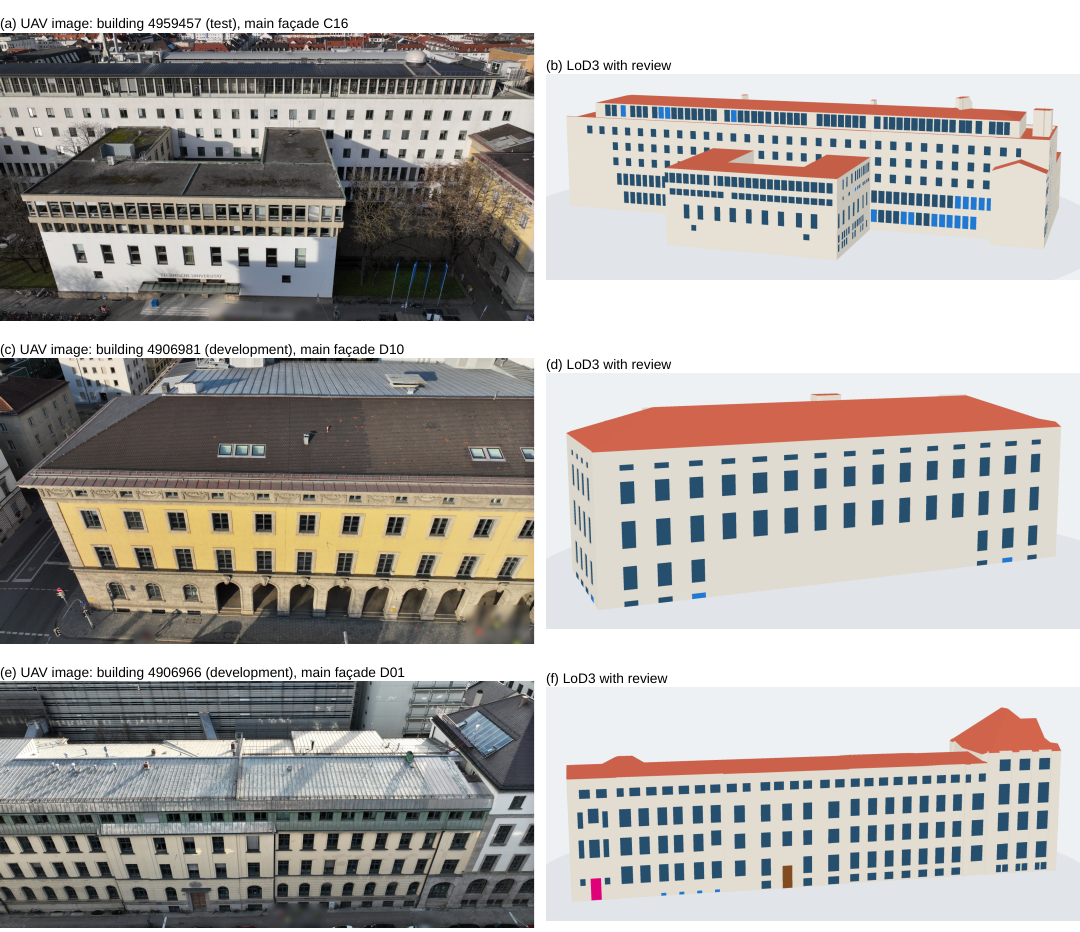}
  \caption{LoD3 models with review of three buildings (left: oblique UAV image of the main fa\c{c}ade; right: the model
  rendered from about the direction of the image). Blue: openings added by the review; magenta: openings whose class the review
  changed to door; the other openings come from the baseline. The buildings are the three with the most ground-truth
  openings on selected fa\c{c}ades, and the main fa\c{c}ade of each is its selected fa\c{c}ade with the most
  ground-truth openings; the image is the one of the review package in which that fa\c{c}ade is most visible. First
  review. People in the images are blurred. \note{Drawn by notes/figure-drafts/src/fig\_gallery.py from prun
  20261208T012233Z-ff7156 (4959457) and 20261207T230900Z-dfad96 (4906981, 4906966), nodes lod3 and vlm\_lod3; images
  and fa\c{c}ades in paper/figures/gallery/G\_gallery.json. Render: from the front of the fa\c{c}ade, turned towards the image side by at most 35\textdegree{} and raised by 10\textdegree, colours of the exported model. Fa\c{c}ade view (default) or the camera of the image (GALLERY\_VIEW=camera; render and image then coincide, checked by blending).
  Check the images for people again before submission; credit TUM2TWIN, CC BY 4.0.}}
  \label{fig:gallery}
\end{figure}

\emph{Processing.} Each building was processed by the whole pipeline of Sec.~\ref{sec:method}
(Fig.~\ref{fig:pipeline}), from the LoD2 reconstruction to the LoD3 models of both variants. Every
step stores the parameters it used with its result; the parameter values in Sec.~\ref{sec:method} are taken from these records, and every number reported here can be traced to the processing that produced it. Fig.~\ref{fig:gallery} shows the LoD3 models  of three buildings, which are generated out of our processing pipeline with review. Results are given for the fa\c{c}ades of development buildings, for those of test buildings, and for both together. Sec.~\ref{sec:exp-results} scores their openings. 

\emph{MLLM.} The review uses Claude Opus 5.5 (\texttt{claude-opus-5-5}) with reasoning effort \emph{high} and at most
\ev{E37}{64k} output tokens per request; the complete prompt for one building, the output schema and the answer are
given in Appendix~\ref{app:prompt}. The prompt was developed on the development buildings and is the same for all
results reported here. The model is not deterministic, so each building was reviewed three times with the same request; the results of the review are the mean of the three reviews, summed per fa\c{c}ade, with the minimum and maximum over the reviews. The three reviews were requested between \ev{E756}{7} and \ev{E757}{8 December 2026}, each with \ev{E754}{35} requests for the \ev{E483}{19} buildings. 
Sec.~\ref{sec:exp-cost} gives the number of requests, the tokens, the cost and the run time.

\emph{Hardware and run time.} All steps of both variants ran on one workstation with an AMD Ryzen 9 9950X3D CPU
(\ev{E460}{16} cores), \ev{E461}{96}~GiB of memory and an NVIDIA RTX 6000 Ada GPU, which only the open-set detector uses; the
MLLM is called through its API. Sec.~\ref{sec:exp-cost} gives the run time.

\subsection{Main results}
\label{sec:exp-results}
\subsubsection{Openings on the selected fa\c{c}ades}
\label{sec:exp-main}
\begin{figure}[H]
  \centering
  \includegraphics[width=0.49\linewidth]{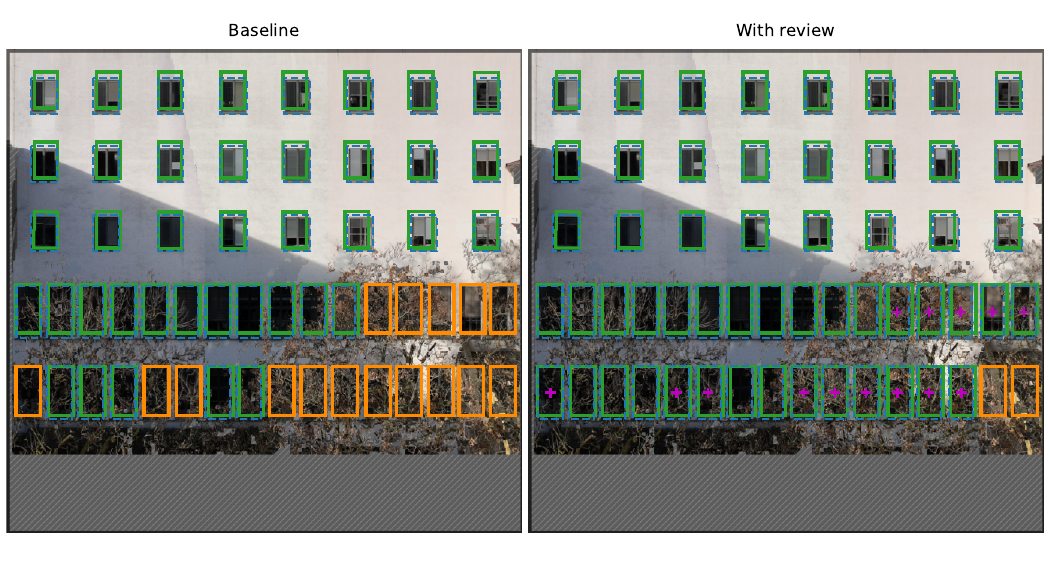}\hfill
  \includegraphics[width=0.49\linewidth]{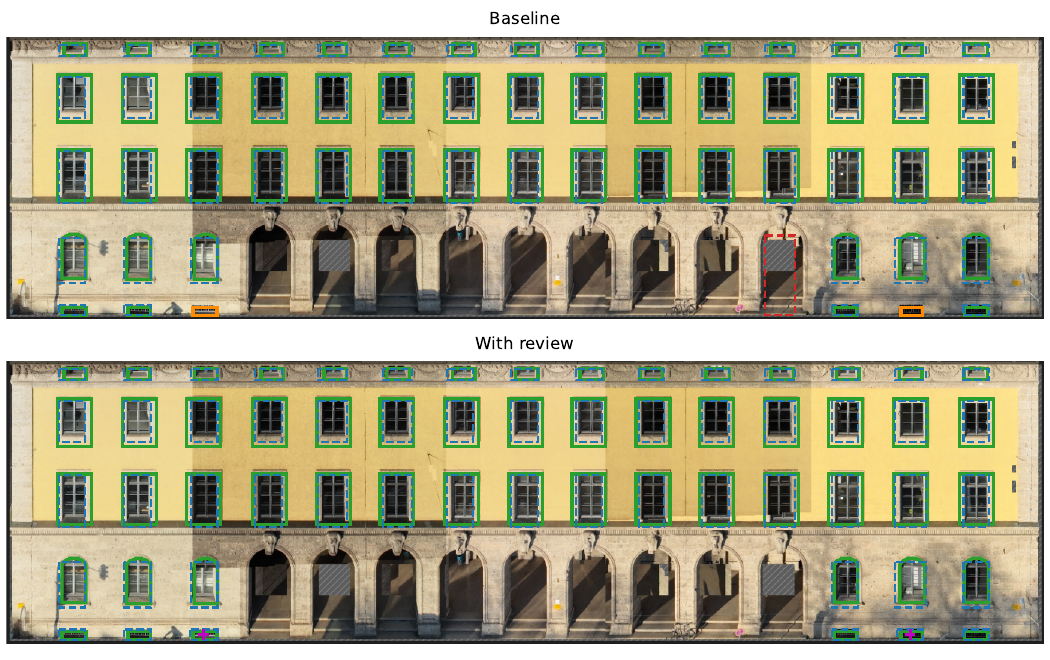}\\[-0.5ex]
  {\small (a)\hspace{0.47\linewidth}(b)}\\[0.5ex]
  \includegraphics[width=0.49\linewidth]{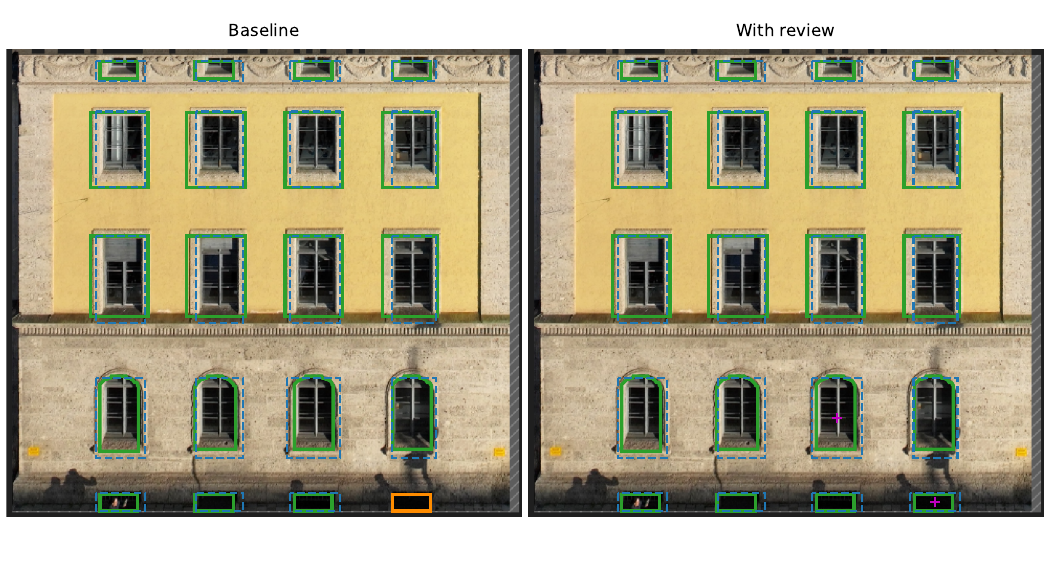}\hfill
  \includegraphics[width=0.49\linewidth]{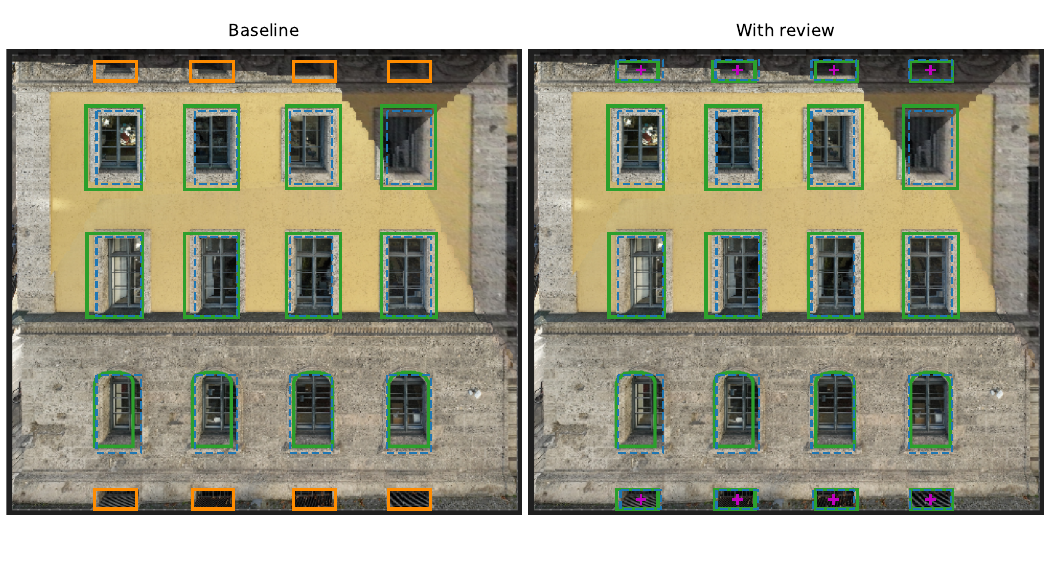}\\[-0.5ex]
  {\small (c)\hspace{0.47\linewidth}(d)}
  \caption{Baseline and with review on four selected fa\c{c}ades, on the mosaic of the rectified views of the ground-truth wall (hatched: seen by no selected view). Ground-truth openings: matched green, missed orange; predictions (dashed): matched blue, false red; $+$: opening added by the review. (a) Fa\c{c}ade C19 of building 4959457 (tier medium). The two lower rows stand behind trees; the baseline finds \ev{E291}{40} of \ev{E293}{56} openings with \ev{E292}{40} predictions, with the first review \ev{E294}{54}  with \ev{E295}{54} predictions, so every opening the review adds is correct.
  (b)--(d) The three ground-truth walls of building 4906981 that carry openings; first review. (b) The long fa\c{c}ade D10: the review adds two basement grilles and deletes the box on an open arcade passage; true positives \ev{E464}{55} $\rightarrow$ \ev{E467}{57} of  \ev{E466}{57}, predictions \ev{E465}{56} $\rightarrow$ \ev{E468}{57}. (c) The south fa\c{c}ade D11: one basement grille added and one window box replaced; true positives \ev{E301}{19} $\rightarrow$ \ev{E304}{20} of
  \ev{E303}{20}, predictions \ev{E302}{19} $\rightarrow$ \ev{E305}{20}. (d) The north fa\c{c}ade D12: four basement grilles and four attic windows added, all matched (the attic windows by two of the three reviews); true positives \ev{E469}{12} $\rightarrow$ \ev{E472}{20} of \ev{E471}{20}, predictions \ev{E470}{12} $\rightarrow$ \ev{E473}{20}. Further examples are provided in Fig.~\ref{fig:selected-b}.
  \note{Drawn by notes/figure-drafts/src/selected\_walls32.py from the matches.json of eval.openings\_gtwalls (runs in paper/figures/selected32/F\_selected\_walls.json; review 1); fa\c{c}ade mosaic by b3ddebug.openings\_eval.mosaic. Check for people before submission; credit TUM2TWIN, CC BY 4.0.}
  \note{Drawn by notes/figure-drafts/src/selected\_walls32.py (D10 D11 D12) from eval.openings\_gtwalls runs 5f6a752370d34da7dbaf (baseline) and 496faf05d5d825b9f9f8 (review 1) of prun 20261207T230900Z-dfad96. (b) shows a bicycle and possibly people at the bottom: check before submission; credit TUM2TWIN, CC BY 4.0.}}
  \label{fig:selected-a}
\end{figure}

Table~\ref{tab:main} gives the results. The values with review are the mean of the three reviews: TP and predictions are averaged over the reviews per fa\c{c}ade and summed over the fa\c{c}ades, and precision, recall and F1 are computed from these sums. The baseline is precise but incomplete, on the fa\c{c}ades of test buildings as on those of development buildings. With review, recall rises and precision falls on both sets, precision most on the test fa\c{c}ades. F1 rises by \ev{E736}{+0.026} on the development fa\c{c}ades (95\,\% interval [\ev{E737}{$-$0.003}, \ev{E738}{+0.053}]), by \ev{E739}{+0.011} [\ev{E740}{$-$0.098}, \ev{E741}{+0.064}] on the test fa\c{c}ades and by \ev{E742}{+0.022} [\ev{E743}{$-$0.012}, \ev{E744}{+0.048}] on all. All three intervals include zero: over \ev{E483}{19} buildings, a few of which carry most of the openings, the gain is not established. The three reviews give nearly the same result: on \ev{E873}{22} of the \ev{E484}{32} fa\c{c}ades they give the same true positives and
predictions; the others differ mostly where the model decides whether to add openings it cannot fully see: rows behind trees, roof windows, basement windows \textcolor{blue}{(Fig.~\ref{fig:selected-a})}. The review adds openings at about the accuracy of the detected ones: SQ stays at \ev{E730}{0.711} (baseline \ev{E544}{0.709}), and F1 rises at every IoU threshold (Appendix~\ref{app:curve}). The median F1 over fa\c{c}ades rises on the development fa\c{c}ades
(\ev{E926}{0.875} to \ev{E711}{0.914}) but falls on the test fa\c{c}ades (\ev{E765}{0.950} to \ev{E722}{0.857}) and on all (\ev{E569}{0.904} to \ev{E733}{0.894}), for the reason given below.

On the test fa\c{c}ades, the gain comes mostly from one fa\c{c}ade, C19, where the review adds
\ev{E759}{14} to \ev{E760}{16} openings behind trees, all of them correct \textcolor{blue}{(Fig.~\ref{fig:selected-a}a)}. It is offset
on five fa\c{c}ades of three test buildings (C03, C04, C05, C07, C08), where every review adds the same \ev{E758}{15} false positives: basement windows or grilles, which the model reports as visible in the plinth and which the ground truth does not contain.\footnote{Appendix~\ref{app:plinth} lists these additions per fa\c{c}ade and review.} Because these fa\c{c}ades are small, they pull down the median per-fa\c{c}ade F1 of
the test fa\c{c}ades. Fa\c{c}ade D13 of the development set shows the same pattern in two of the three reviews. \tbd{Whether these basement openings exist (omission of the ground truth) or not
(error of the model): check the oblique images of the plinths of C03--C08 and D13; for the discussion only, the
results stay as they are.}

\begin{table}[t]
  \centering
  \caption{Opening instances on the selected fa\c{c}ades (Sec.~\ref{sec:eval-select}), for fa\c{c}ades of development
  buildings, of test buildings and all. TP, predictions and ground-truth instances are summed over the fa\c{c}ades
  before the rates are computed. Liberal: the comparison point of Sec.~\ref{sec:exp-liberal} (box threshold 0.20,
  $S_{\min}=0.25$). With review: mean of the three reviews per fa\c{c}ade, summed (hence fractional counts); F1 of
  single reviews \ev{E712}{0.922}--\ev{E713}{0.936}, \ev{E723}{0.903}--\ev{E724}{0.915} and
  \ev{E734}{0.916}--\ev{E735}{0.930}. F1 at other IoU thresholds: Table~\ref{tab:curve}.}
  \label{tab:main}
  \small
  \setlength{\tabcolsep}{4pt}
  \begin{tabular}{llrrrrrrr}
    \toprule
    Fa\c{c}ades & Variant & TP & Pred. & GT & P $\uparrow$ & R $\uparrow$ & F1 $\uparrow$ & SQ $\uparrow$ \\
    \midrule
    Development & Baseline & \ev{E510}{458} & \ev{E511}{491} & \ev{E512}{526} & \ev{E513}{0.933} & \ev{E514}{0.871} & \ev{E509}{0.901} & \ev{E515}{0.725} \\
     & Liberal & \ev{E518}{459} & \ev{E519}{493} & \ev{E520}{526} & \ev{E521}{0.931} & \ev{E522}{0.873} & \ev{E523}{0.901} & \ev{E524}{0.725} \\
     & With review & \ev{E703}{490.7} & \ev{E704}{532.7} & \ev{E512}{526} & \ev{E705}{0.921} & \ev{E706}{0.933} & \ev{E707}{0.927} & \ev{E708}{0.725} \\
    \midrule
    Test & Baseline & \ev{E527}{185} & \ev{E528}{197} & \ev{E529}{215} & \ev{E530}{0.939} & \ev{E531}{0.860} & \ev{E508}{0.898} & \ev{E532}{0.669} \\
     & Liberal & \ev{E535}{189} & \ev{E536}{203} & \ev{E537}{215} & \ev{E538}{0.931} & \ev{E539}{0.879} & \ev{E540}{0.904} & \ev{E541}{0.671} \\
     & With review & \ev{E714}{202.3} & \ev{E715}{230.3} & \ev{E529}{215} & \ev{E716}{0.878} & \ev{E717}{0.941} & \ev{E718}{0.909} & \ev{E719}{0.678} \\
    \midrule
    All & Baseline & \ev{E503}{643} & \ev{E504}{688} & \ev{E502}{741} & \ev{E505}{0.935} & \ev{E506}{0.868} & \ev{E507}{0.900} & \ev{E544}{0.709} \\
     & Liberal & \ev{E547}{648} & \ev{E548}{696} & \ev{E549}{741} & \ev{E550}{0.931} & \ev{E551}{0.874} & \ev{E552}{0.902} & \ev{E553}{0.709} \\
     & With review & \ev{E725}{693.0} & \ev{E726}{763.0} & \ev{E502}{741} & \ev{E727}{0.908} & \ev{E728}{0.935} & \ev{E729}{0.922} & \ev{E730}{0.711} \\
    \bottomrule
  \end{tabular}
\end{table}

\subsubsection{What the review changes}
\label{sec:exp-edits}
Table~\ref{tab:edits} traces the effect of the review edit by edit. It counts the edits by type, as the mean of the three reviews, and gives, for each type, how many helped and how many hurt.
Each opening is traced to the instance it falls into on its ground-truth wall: an added opening helps if its instance is a true positive and hurts if it is a false positive; a deletion helps if it removes a false positive and hurts if it removes a true positive; for the other edits, and for a deletion whose instance contains other openings, the outcome is the change of the status of the instance. An edit is neutral if it changes the status of no instance: a size change that leaves the IoU of its instance on the same side of the threshold, a class change, which affects the matching only where the door rule changes the geometry since windows and doors are not distinguished, or the deletion of an opening that overlaps or touches a kept one: the two are rasterised into one instance (Sec.~\ref{sec:eval-match}), and without the deleted opening this instance keeps its status.

Each review edited about \ev{E787}{26.3} of the \ev{E484}{32} selected fa\c{c}ades, and the checks rejected
\ev{E755}{none} of the edits of the three reviews. Almost the whole gain comes from additions: of the \ev{E788}{82.0} openings added per review on average, \ev{E789}{51.0} are true positives. The edits on existing
openings change little. Deletions help \ev{E775}{5.0} times on average, by removing boxes on a letterbox, on a
house-number plate, on an open arcade arch (D10, \textcolor{blue}{Fig.~\ref{fig:selected-a}b}) and boxes that cover two windows or only part of one, and hurt \ev{E776}{0.7} times, where the model took a window for a sign plate. Class changes to door help \ev{E779}{2.0} times (arched entrance doors whose box the detector had placed as a window) and hurt \ev{E780}{1.0} time, at an open doorway on D19 whose new door outline no longer matches the ground truth. The size changes did not alter any match. 

The false additions, \ev{E790}{31.0} per review on average, are of two kinds. \ev{E792}{7.3} overlap a ground-truth opening with an IoU below the threshold (at most \ev{E793}{0.477}): the model found the opening, but the size or position it gave misses the threshold, as for a band of four attic windows on C06, which two reviews add as four separate openings that overlap the ground truth only partly. The other \ev{E791}{23.7} overlap no ground-truth opening; most of them are the basement openings of Sec.~\ref{sec:exp-main}.
Openings the model marks as inferred, from the regularity of the fa\c{c}ade rather than from a view, are not less often correct: \ev{E797}{6.0} of \ev{E796}{7.0} are true positives, against \ev{E795}{45.0} of the \ev{E794}{75.0} openings marked as observed. These counts are small.
\note{Values from notes/evidence-scripts/edits32.py and edits32\_summary.py (read-only rebuild of the instance of each opening with the code of eval.openings\_gtwalls, per-wall counts checked against per\_wall.csv; ledger E766--E797); not a b3d2 stage.}

\begin{table}[t]
  \centering
  \caption{Edits of the MLLM review by type on the \ev{E484}{32} selected fa\c{c}ades, mean of the three reviews.
  Helped / hurt: outcome against the ground truth; neutral: no change of the status of any instance. \texttt{add\_row}
  items are counted as \texttt{add\_rel}. An added opening that is rasterised into one instance with a kept, already
  matched opening is neutral; it is counted among the \ev{E789}{51.0} added openings in true positives
  (Sec.~\ref{sec:exp-edits}), but not as helped.}
  \label{tab:edits}
  \begin{tabular}{lrrrr}
    \toprule
    Edit type & Accepted & Helped & Hurt & Neutral \\
    \midrule
    \texttt{add\_rel} / \texttt{add\_row} & \ev{E766}{65.3} & \ev{E767}{37.3} & \ev{E768}{28.0} & \ev{E769}{0.0} \\
    \texttt{add\_like}                    & \ev{E770}{16.7} & \ev{E771}{13.3} & \ev{E772}{3.0} & \ev{E773}{0.3} \\
    \texttt{delete}                       & \ev{E774}{8.3} & \ev{E775}{5.0} & \ev{E776}{0.7} & \ev{E777}{2.7} \\
    \texttt{class}                        & \ev{E778}{5.0} & \ev{E779}{2.0} & \ev{E780}{1.0} & \ev{E781}{2.0} \\
    \texttt{resize\_like}                 & \ev{E782}{2.0} & \ev{E783}{0.0} & \ev{E784}{0.0} & \ev{E785}{2.0} \\
    \texttt{merge}                        & \ev{E786}{0.0} & --- & --- & --- \\
    \midrule
    Rejected by the checks                & \ev{E755}{0} & \multicolumn{3}{c}{---} \\
    \bottomrule
  \end{tabular}
\end{table}

\tbd{Optional figure: typical wrong edits (the basement openings on C05, the attic band on C06), with the reason the model gave.}

\subsubsection{Cost and run time of the review}
\label{sec:exp-cost}
Table~\ref{tab:cost} gives the requests, tokens and API cost of one review of the \ev{E818}{19} buildings
with selected fa\c{c}ades, as the mean of the three reviews. The \ev{E811}{4} buildings reviewed in
two stages (Sec.~\ref{sec:review}) account for most of the cost: \ev{E817}{2.20}~USD per
building on average, against \ev{E810}{0.32}~USD for a building reviewed in one request.
The costs are computed from the recorded tokens and the list prices of the model; they are not invoiced amounts, and
they cover only the responses used for the results, not further calls during development.

The whole method, from the LoD2 reconstruction to the LoD3 models of both variants with all quality checks, takes
\ev{E865}{5141}~s for the \ev{E818}{19} buildings with the first review, with a median of
\ev{E866}{124}~s per building (\ev{E867}{73}--\ev{E868}{1603}~s). The review
takes \ev{E850}{4000}~s of it, a share of \ev{E854}{77.8}\,\%, which includes the
waiting for the API; the other two reviews took \ev{E870}{3784} and \ev{E871}{3477}~s. Table~\ref{tab:runtime}
gives the run time of each step. The preparation of the input images, such as orientation and depth maps, is not
included.
\note{Values from notes/evidence-scripts/cost32.py (ledger E804--E871).}

\begin{table}[t]
  \centering
  \caption{Requests, tokens and API cost of one MLLM review of the \ev{E818}{19} buildings with selected
  fa\c{c}ades, mean of the three reviews. Input tokens include those read from and written to the prompt cache; output
  tokens include thinking tokens, which are also given separately. Cost at list prices, per 1M tokens: input
  \ev{E416}{4}~USD, cache write \ev{E417}{5}~USD, cache read \ev{E418}{0.20}~USD, output \ev{E419}{20}~USD.}
  \label{tab:cost}
  \small
  \begin{tabular}{lrrrrrrr}
    \toprule
    Review & Buildings & Requests & Input & Output & of which & Cost & Cost per \\
           &           &          & tokens & tokens & thinking & (USD) & building (USD) \\
    \midrule
    One request & \ev{E804}{15} & \ev{E805}{15} & \ev{E806}{699\,010} & \ev{E807}{114\,963} & \ev{E808}{65\,609} & \ev{E809}{4.84} & \ev{E810}{0.32} \\
    Two stages  & \ev{E811}{4} & \ev{E812}{20} & \ev{E813}{854\,454} & \ev{E814}{286\,447} & \ev{E815}{179\,141} & \ev{E816}{8.81} & \ev{E817}{2.20} \\
    \midrule
    All         & \ev{E818}{19} & \ev{E819}{35} & \ev{E820}{1\,553\,464} & \ev{E821}{401\,410} & \ev{E822}{244\,750} & \ev{E823}{13.65} & \ev{E824}{0.72} \\
    \bottomrule
  \end{tabular}
\end{table}

\begin{table}[t]
  \centering
  \caption{Run time of each step on the \ev{E818}{19} buildings with selected fa\c{c}ades, with the first
  review, from the recorded run times, which include the start of the containers and the loading of models.}
  \label{tab:runtime}
  \small
  \begin{tabular}{lrrrr}
    \toprule
    Step & Total (s) & Median per building (s) & Range (s) & Share (\%) \\
    \midrule
    LoD2 reconstruction (Sec.~\ref{sec:lod2}) & \ev{E825}{53.5} & \ev{E826}{2.2} & \ev{E827}{2.0}--\ev{E828}{8.3} & \ev{E829}{1.0} \\
    Fa\c{c}ade views (Sec.~\ref{sec:views}) & \ev{E830}{94.5} & \ev{E831}{3.5} & \ev{E832}{2.7}--\ev{E833}{18.7} & \ev{E834}{1.8} \\
    Detection (Sec.~\ref{sec:detect}) & \ev{E835}{502.9} & \ev{E836}{15.2} & \ev{E837}{7.3}--\ev{E838}{143.4} & \ev{E839}{9.8} \\
    Multi-view fusion (Sec.~\ref{sec:detect}) & \ev{E840}{27.3} & \ev{E841}{0.6} & \ev{E842}{0.5}--\ev{E843}{9.4} & \ev{E844}{0.5} \\
    Review: input (Sec.~\ref{sec:review}) & \ev{E845}{346.8} & \ev{E846}{11.6} & \ev{E847}{10.3}--\ev{E848}{78.2} & \ev{E849}{6.7} \\
    Review: requests and edits (Sec.~\ref{sec:review}) & \ev{E850}{3999.7} & \ev{E851}{85.5} & \ev{E852}{39.8}--\ev{E853}{1335.1} & \ev{E854}{77.8} \\
    LoD3 assembly, both variants (Sec.~\ref{sec:lod3}) & \ev{E855}{14.0} & \ev{E856}{0.7} & \ev{E857}{0.7}--\ev{E858}{1.0} & \ev{E859}{0.3} \\
    Quality checks, both variants & \ev{E860}{102.7} & \ev{E861}{5.0} & \ev{E862}{4.7}--\ev{E863}{9.1} & \ev{E864}{2.0} \\
    \midrule
    All steps & \ev{E865}{5141} & \ev{E866}{124} & \ev{E867}{73}--\ev{E868}{1603} & 100 \\
    \bottomrule
  \end{tabular}
\end{table}

\subsubsection{Walls hardly covered by the selected views}
\label{sec:exp-strata}
The selected fa\c{c}ades are seen by the images by construction. The review, however, sees the original oblique
images of the whole building, whereas the detector only uses the parts of a wall that its selected views show, so it can also add
openings on walls that these views hardly cover (tier poor: wall coverage below \ev{E289}{0.2}, or no view or no matching
wall in the input model). On the \ev{E798}{327} ground-truth walls of tier poor on the \ev{E483}{19} buildings, which
carry \ev{E799}{98} ground-truth openings, all of them on development buildings, the baseline finds
\ev{E800}{0}; with the review, \ev{E801}{46.7} of them are found with \ev{E802}{47.7} predictions, a recall of
\ev{E803}{0.476}. These walls were not checked like the selected fa\c{c}ades, so offsets of the ground truth may lower
this recall, and its precision is not interpreted.

\subsection{Ablation and a liberal baseline}
\label{sec:exp-analysis}
\subsubsection{Steps of the fusion}
\label{sec:exp-ablation}
Table~\ref{tab:ablation} switches off the three steps that follow the voting (Sec.~\ref{sec:detect}) one at a time and
all together, and, separately, the parallax correction before the voting, always on the same detections. Regularisation
is the step that matters: without it, F1 on all selected fa\c{c}ades drops ($\Delta$F1 \ev{E557}{$-$0.034}, 95\,\%
interval [\ev{E558}{$-$0.059}, \ev{E559}{$-$0.015}]; development \ev{E560}{$-$0.032}, test \ev{E561}{$-$0.039}) with
almost the same number of predictions. F1 at an IoU of 0.3 hardly changes, but F1 at 0.7 drops: without the common
bottom and top of a row and the common centre and width of a column, the errors of single boxes remain, and some
matches fall below the IoU threshold. Gap filling adds one true positive. The door rule leaves the scores unchanged,
since they do not distinguish windows and doors; among the true positives it corrects \ev{E566}{one} window predicted as
a door but turns a ground-truth door into a window (doors predicted as windows: \ev{E567}{2} with the rule,
\ev{E568}{1} without).

Without the parallax correction, F1 drops by about as much ($\Delta$F1 \ev{E948}{$-$0.037}
[\ev{E949}{$-$0.083}, \ev{E950}{$-$0.005}]), with the same pattern: F1 at 0.3 is unchanged and F1 at 0.7 drops, so the correction moves the boxes but does not decide which openings are found. 

\begin{table}[t]
  \centering
  \caption{Steps of the fusion on all \ev{E484}{32} selected fa\c{c}ades. $\Delta$F1: difference to the full fusion, with
  the 95\,\% interval of a paired bootstrap over the \ev{E483}{19} buildings.}
  \label{tab:ablation}
  \small
  \setlength{\tabcolsep}{4pt}
  \begin{tabular}{lrrrcrrr}
    \toprule
    Fusion & P $\uparrow$ & R $\uparrow$ & F1 $\uparrow$ & $\Delta$F1 [95\,\%] & F1$_{0.3}$ & F1$_{0.7}$ & Median F1 \\
    \midrule
    Full & \ev{E505}{0.935} & \ev{E506}{0.868} & \ev{E507}{0.900} & --- & \ev{E545}{0.931} & \ev{E546}{0.505} & \ev{E569}{0.904} \\
    Without regularisation & \ev{E570}{0.901} & \ev{E571}{0.834} & \ev{E556}{0.866} & \ev{E557}{$-$0.034} [\ev{E558}{$-$0.059}, \ev{E559}{$-$0.015}] & \ev{E563}{0.929} & \ev{E564}{0.450} & \ev{E572}{0.838} \\
    Without gap filling & \ev{E573}{0.934} & \ev{E574}{0.866} & \ev{E575}{0.899} & \ev{E576}{$-$0.001} [\ev{E577}{$-$0.003}, \ev{E578}{+0.000}] & \ev{E579}{0.930} & \ev{E580}{0.506} & \ev{E581}{0.904} \\
    Without door rule & \ev{E582}{0.936} & \ev{E583}{0.866} & \ev{E584}{0.900} & \ev{E585}{0.000} [\ev{E586}{$-$0.003}, \ev{E587}{+0.002}] & \ev{E588}{0.929} & \ev{E589}{0.506} & \ev{E590}{0.905} \\
    
    Without all three & \ev{E591}{0.901} & \ev{E592}{0.831} & \ev{E593}{0.865} & \ev{E594}{$-$0.035} [\ev{E595}{$-$0.061}, \ev{E596}{$-$0.016}] & \ev{E597}{0.928} & \ev{E598}{0.449} & \ev{E599}{0.838} \\
    \midrule
    Without parallax correction & \ev{E945}{0.898} & \ev{E946}{0.831} & \ev{E947}{0.863} & \ev{E948}{$-$0.037} [\ev{E949}{$-$0.083}, \ev{E950}{$-$0.005}] & \ev{E951}{0.931} & \ev{E952}{0.397} & \ev{E953}{0.879} \\
    \bottomrule
  \end{tabular}
\end{table}

\subsubsection{A more liberal detector}
\label{sec:exp-liberal}
The review raises recall mainly by adding openings. A detector with lower thresholds also finds more openings, so the
gain of the review might be had without it. The baseline was therefore run with \ev{E501}{12} combinations of the box
threshold of the detector (0.25, 0.20, 0.15, 0.10; text threshold the smaller of 0.20 and the box threshold) and the
minimum support $S_{\min}$ of the fusion (0.25, 0.15, 0.05), all other settings unchanged (Appendix~\ref{app:liberal}).
The comparison point was fixed by a rule written down before these results were seen: among the combinations with no
more predictions on the development fa\c{c}ades than the first review (\ev{E600}{537}), the one with the highest F1
there. It is box threshold 0.20 with $S_{\min}=0.25$.

\begin{figure}[H]
  \centering
  \includegraphics[width=\linewidth]{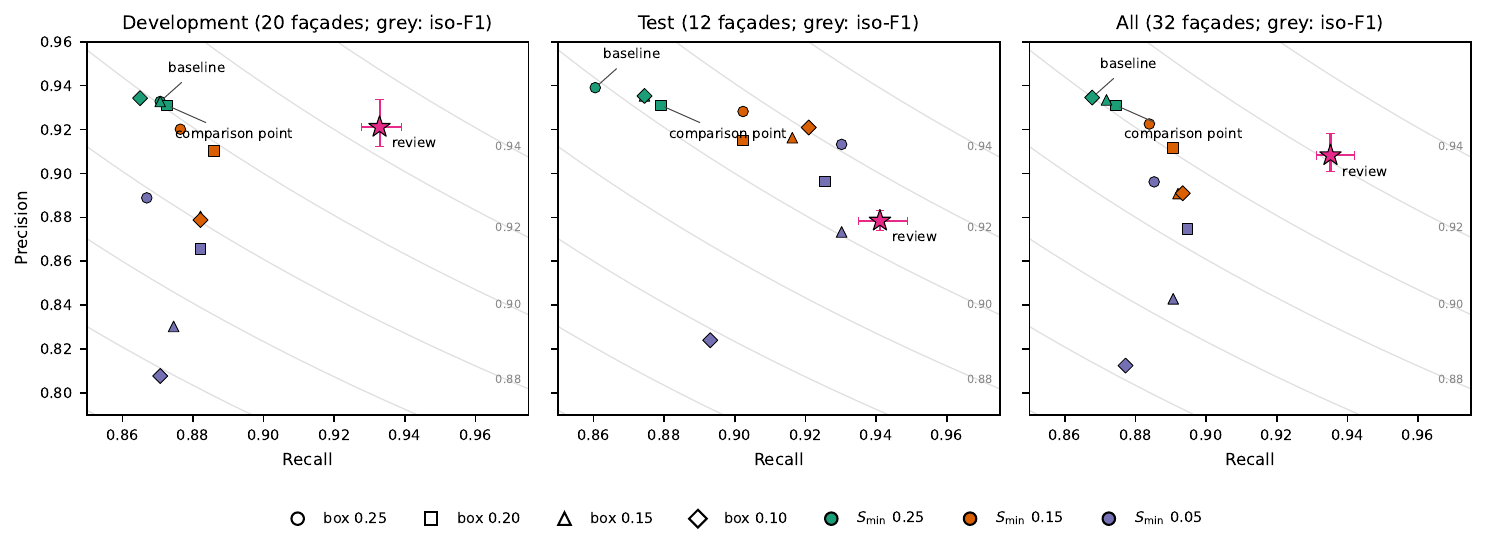}
  \caption{Precision and recall of the twelve combinations of box threshold (marker) and minimum support $S_{\min}$
  (colour) of Sec.~\ref{sec:exp-liberal}, and of the review (star: mean of three reviews; bars: minimum and maximum over
  the reviews), on the selected fa\c{c}ades of development buildings, of test buildings and all. Grey: lines of equal
  F1. \note{Drawn by notes/figure-drafts/src/fig\_liberal\_pr.py from notes/evidence-scripts/out/liberal32.json and main3.json (ledger E600--E702, E703--E735).}}
  \label{fig:liberal}
\end{figure}

Lower thresholds trade precision for recall. Fig.~\ref{fig:liberal} places the review among the combinations. On the
development fa\c{c}ades and on all fa\c{c}ades, no combination comes near its recall: over all fa\c{c}ades the highest
recall of the grid is \ev{E764}{0.895}, reached with \ev{E762}{758} predictions (box threshold 0.20, $S_{\min}=0.05$),
against \ev{E728}{0.935} for the review with \ev{E726}{763}. Lower thresholds add boxes where the detector already
responds, whereas the review adds openings the detector does not respond to at all, such as those behind the trees of
C19. Against the comparison point, the difference in F1 is \ev{E745}{+0.026} [\ev{E746}{$-$0.008}, \ev{E747}{+0.056}]
on the development fa\c{c}ades, \ev{E748}{+0.004} [\ev{E749}{$-$0.088}, \ev{E750}{+0.046}] on the test fa\c{c}ades and
\ev{E751}{+0.020} [\ev{E752}{$-$0.013}, \ev{E753}{+0.044}] on all. On the test fa\c{c}ades alone, the liberal detector
does as well as the review: lowering $S_{\min}$ raises recall to \ev{E606}{0.930}, close to the \ev{E717}{0.941} of the
review, and \ev{E879}{five} of the twelve combinations reach a higher F1 than the review (mean of three reviews) there,
at most \ev{E634}{0.922} (box threshold 0.25, $S_{\min}=0.05$), a combination with an F1 of \ev{E631}{0.878} on the
development fa\c{c}ades, on which the comparison point was fixed.

\subsection{Discussion}
\label{sec:discussion}
\emph{What the review adds.} The review complements the detector rather than replacing it: the baseline is precise but
incomplete, and the review raises recall at some cost in precision, through added openings that a more liberal detector
does not provide (Sec.~\ref{sec:exp-liberal}); on existing openings there is little to correct. Additions that take over
the size and row of existing openings are more often correct than those read in metres from the grid, although the
latter are used where there is no opening to refer to (Table~\ref{tab:edits}). Most false additions are openings the
model reports as visible and the ground truth does not contain, above all basement openings in the plinth; they recur in
every review, so they are not noise of single answers, and the check of the edits, which excludes only edits that cannot
be carried out, does not catch them.

\label{sec:gt-gaps}
\emph{Ground truth.} Of the \ev{E200}{55} candidate fa\c{c}ades, \ev{E365}{7} lack ground-truth openings that the
images show, and on \ev{E872}{16} of the others the ground-truth openings deviate from the visible ones by more than
\ev{E203}{0.2}~m even after the parallax correction; the offset also contains errors of the image orientation. The
scores therefore hold for fa\c{c}ades that are seen by the images and agree with the ground truth, not for an arbitrary
wall; the walls hardly covered by the views (Sec.~\ref{sec:exp-strata}) are not part of these scores.

\label{sec:limitations}
\emph{Limitations.} The evaluation covers one campus and \ev{E484}{32} fa\c{c}ades of \ev{E483}{19} buildings. The
method, its parameters and the prompt were developed on the development buildings. The selection was defined after scores summed over walls had been seen, admits fa\c{c}ades whose plinth cannot be judged with certainty, and one reviewer judged the fa\c{c}ades. The review uses one commercial model; the three reviews per building show how much its answers vary. With \ev{E483}{19} buildings, of which only \ev{E486}{7} are test buildings, the intervals of the differences in F1 are wide and include zero. Whether the basement openings the review adds exist has not been checked, so part of the false positives on the selected fa\c{c}ades may be omissions of the ground truth. The definition of openings in the prompt need not agree with the ground truth everywhere: on D16, the ground truth models an open passage as an opening, which the review, following its definition, does not add (Fig.~\ref{fig:selected-b}). The review cannot repair a wall that the input LoD2 model lacks or misplaces, and the registration of the images was taken over without a new check.

\section{Conclusion}
\label{sec:conclusion}
This paper presented FR-LoD3, which adds openings to a given LoD2 model with a zero-shot detector, a fusion over
views that corrects each view for parallax and lets it vote only where it sees the wall, and an MLLM review of the fused openings. The model sees the original images of the whole building and returns typed edits, which are checked and applied by deterministic code. On \ev{E484}{32} selected fa\c{c}ades of \ev{E483}{19} buildings of the TUM2TWIN campus, detection and fusion alone reach a precision of \ev{E505}{0.935} at a recall of \ev{E506}{0.868}. The review raises recall to \ev{E728}{0.935}, beyond the recall of any of twelve more liberal settings of the detector, mainly by adding openings, and it finds openings on walls that the selected views hardly cover, where the detector finds none. It also adds openings the ground truth does not contain, so precision falls to \ev{E727}{0.908}, and the gain in F1, from \ev{E507}{0.900} to \ev{E729}{0.922}, is not established on this number of buildings. All modules proposed in this paper are built around a detector and an MLLM, so the pipeline can also be used with other combinations of opening detectors and MLLMs or vision-language models.

Three directions follow for future work. First, other MLLMs and vision-language models can be used for the
review and for the reconstruction itself, and compared by the quality of the resulting openings, the numbers of input and output tokens, and the run time. Along this direction, open-source and closed-source models can be compared in two separate tracks. Second, the review can be extended from openings to other building parts, such as balconies and dormers, to check and correct the parts already reconstructed and to complete missing ones. Third, LoD3 ground truth with richer and finer detail, together with fine-grained quality measures, is needed
so that LoD3 models completed can be evaluated systematically. 

\bibliographystyle{plainnat3}
\bibliography{references}

\end{document}


\maketitle

\appendix
\setcounter{figure}{0}
\setcounter{table}{0}
\renewcommand{\thefigure}{A\arabic{figure}}
\renewcommand{\thetable}{A\arabic{table}}
\renewcommand{\theHfigure}{A\arabic{figure}}
\renewcommand{\theHtable}{A\arabic{table}}

\section{Details of the evaluation}
\label{app:eval}

\subsection{Ground-truth walls and openings}
\label{app:match}
The ground-truth building of a building is the one whose convex hull, buffered by \ev{E281}{1.0}~m, contains most
midpoints of the walls of the input LoD2 model. Of a WallSurface, only the vertical polygons parallel to its largest polygon are used, in the
plane of the largest one, and the extent of the wall is these polygons together with its openings, since LoD3 walls
have holes where the openings are.

Most ground-truth openings are children of a WallSurface. TUM2TWIN also stores some windows and doors as city objects
of their own, attached to no surface; each of these is assigned to the ground-truth wall that is parallel to it, whose
plane lies within \ev{E44}{0.6}~m of its centre and whose extent holds the centre up to \ev{E63}{0.2}~m, and, failing
that, to a parallel wall whose extent, or one of whose openings, comes within \ev{E67}{0.2}~m of the opening (some
walls are cut into strips around their windows, and in ribbons of windows there is no wall between them); the nearest
plane wins. Openings on RoofSurfaces and on dormer walls (walls whose bottom is at least \ev{E68}{1.0}~m above the
lowest wall point of the building and stands on a roof face steeper than \ev{E69}{10}\textdegree) are excluded. Each
remaining opening is represented by the convex hull of its vertical faces ($|n_z| < \ev{E70}{0.3}$) projected onto
its wall. Instances are connected components with \ev{E64}{4}-connectivity.

Two properties of the matching matter when reading the scores. Touching openings merge into one instance after rasterisation, while openings with a gap between them stay separate: a double window modelled as two such windows in the ground truth and detected as one box typically gives one false positive and two false negatives. And a WallSurface that spans two parallel planes, such as a front fa\c{c}ade and the
wall of an arcade behind it, is represented by the plane of its largest part.

\subsection{Coverage tiers}
\label{app:tiers}
Cells below the height of a neighbouring building are found by probing a band \ev{E51}{1--3}~m outside the wall in
columns of \ev{E52}{0.5}~m for ALS building points; a column counts if at least \ev{E53}{0.5} of it has points, and
the neighbour height is their \ev{E54}{0.9} quantile. A remaining cell is covered if it lies within \ev{E277}{0.6}~m
of a parallel wall of the input LoD2 model and, projected onto that wall, inside the validity mask of at least one view selected for
it; occluded parts are not in the mask. The tiers are tested in the order attached, good, poor, medium.

\subsection{F1 against the IoU threshold}
\label{app:curve}
Table~\ref{tab:curve} gives F1 at IoU thresholds from 0.3 to 0.9 for the baseline and the review (mean of the three
reviews, counts averaged per fa\c{c}ade before summing), with the one-to-one assignment of Sec.~\ref{sec:eval-match}
counted at each threshold. Over all fa\c{c}ades, F1 is higher with review at every threshold; on the development fa\c{c}ades alone, this does not hold at 0.9, where hardly any opening matches (\ev{E917}{0.015} against \ev{E905}{0.016}).

\begin{table}[!htb]
  \centering
  \caption{F1 of the openings on the selected fa\c{c}ades at IoU thresholds from 0.3 to 0.9; 0.5 is the main
  measure (Table~\ref{tab:main}).}
  \label{tab:curve}
  \small
  \begin{tabular}{llrrrrrrr}
    \toprule
    Fa\c{c}ades & Variant & 0.3 & 0.4 & 0.5 & 0.6 & 0.7 & 0.8 & 0.9 \\
    \midrule
    Development & Baseline & \ev{E516}{0.930} & \ev{E902}{0.920} & \ev{E509}{0.901} & \ev{E903}{0.800} & \ev{E517}{0.564} & \ev{E904}{0.185} & \ev{E905}{0.016} \\
     & With review & \ev{E709}{0.956} & \ev{E914}{0.952} & \ev{E707}{0.927} & \ev{E915}{0.824} & \ev{E710}{0.591} & \ev{E916}{0.192} & \ev{E917}{0.015} \\
    \midrule
    Test & Baseline & \ev{E533}{0.932} & \ev{E906}{0.922} & \ev{E508}{0.898} & \ev{E907}{0.655} & \ev{E534}{0.359} & \ev{E908}{0.068} & \ev{E909}{0.000} \\
     & With review & \ev{E720}{0.939} & \ev{E918}{0.930} & \ev{E718}{0.909} & \ev{E919}{0.675} & \ev{E721}{0.395} & \ev{E920}{0.091} & \ev{E921}{0.013} \\
    \midrule
    All & Baseline & \ev{E545}{0.931} & \ev{E910}{0.921} & \ev{E507}{0.900} & \ev{E911}{0.759} & \ev{E546}{0.505} & \ev{E912}{0.151} & \ev{E913}{0.011} \\
     & With review & \ev{E731}{0.951} & \ev{E922}{0.945} & \ev{E729}{0.922} & \ev{E923}{0.780} & \ev{E732}{0.533} & \ev{E924}{0.162} & \ev{E925}{0.015} \\
    \bottomrule
  \end{tabular}
\end{table}

\subsection{Windows and doors}
\label{app:doors}
Among the true positives on the selected fa\c{c}ades, the baseline predicts \ev{E927}{two} matched ground-truth doors
as windows, \ev{E929}{one} as a door and \ev{E931}{no} window as a door; with review, \ev{E928}{1.0} matched door is
predicted as a window and \ev{E930}{4.0} as doors, and \ev{E932}{3.0} windows as doors (means of the three reviews).
With \ev{E496}{12} doors in the ground truth, these counts are too small for a class score.

\section{LoD3 models and quality checks}
\label{app:checks}
Table~\ref{tab:checks} gives the outcomes
of the quality checks on the \ev{E483}{19} buildings, for the baseline and the first review. All LoD3 models of both variants are closed. On the development buildings all models are valid; on
the test buildings, val3dity reports errors for \ev{E880}{three} models of the baseline and \ev{E881}{two} with
review. On \ev{E882}{two} of these buildings (4906965, 4906970), the errors are consecutive duplicate points that are
already in the LoD2.2 solid of roofer and are carried into the LoD3 model; the third, an intersection of rings in the
baseline model of 4959457, does not occur with review. On 4906965, the insertion skips \ev{E884}{0.17} of the openings
of the baseline and \ev{E885}{0.13} with review, which overlap or lie outside the wall; the scores of
Sec.~\ref{sec:exp-main} compare the opening lists and do not include these losses (Sec.~\ref{sec:eval-match}). The
opening-support check fails on \ev{E877}{nine} buildings in both variants, all of them on view coverage; with review, it
also fails on the multi-view fraction of \ev{E878}{two} buildings. This follows from the added openings: they have no
detection behind them and count as single-view, so the multi-view fraction measures the share of openings with
multi-view detection evidence, not the quality of the review.

\ev{E887}{Eight} stopping checks were waived by the author. The point-cloud check was waived on
\ev{E888}{five} attached buildings, on which the shift between footprint and points cannot be measured (for two of
them, the recorded reason is only ``for experiment purpose''), and on 4907514, whose measured shift of
\ev{E889}{0.71}~m exceeds the threshold of \ev{E197}{0.5}~m. The LoD2-fit check was waived on 4906965 and 4959457,
whose RMSE of the check points, \ev{E890}{0.70} and \ev{E891}{0.55}~m, exceeds the threshold of \ev{E892}{0.5}~m. No
building was removed because of a check, and all of them are included in all results.

\begin{table}[!htb]
  \centering
  \caption{Buildings that fail a quality check (failed / waived), on the \ev{E1}{12} development and \ev{E486}{7} test
  buildings, baseline (B) and with review (R, first review). The point-cloud and LoD2-fit checks precede the variants.
  A waived check would otherwise have stopped the dependent steps; a failed check only marks the building.}
  \label{tab:checks}
  \small
  \begin{tabular}{lcccc}
    \toprule
    Check & \multicolumn{2}{c}{Development} & \multicolumn{2}{c}{Test} \\
    \cmidrule(lr){2-3}\cmidrule(lr){4-5}
          & B & R & B & R \\
    \midrule
    Point cloud (Sec.~\ref{sec:lod2}) & \multicolumn{2}{c}{\ev{E895}{4} waived} & \multicolumn{2}{c}{\ev{E896}{2} waived} \\
    LoD2 fit (Sec.~\ref{sec:lod2}) & \multicolumn{2}{c}{\ev{E900}{0}} & \multicolumn{2}{c}{\ev{E897}{2} waived} \\
    Opening support (Sec.~\ref{sec:detect}) & \ev{E898}{5} & \ev{E898}{5} & \ev{E899}{4} & \ev{E899}{4} \\
    Validity (Sec.~\ref{sec:lod3}) & \ev{E900}{0} & \ev{E900}{0} & \ev{E880}{3} & \ev{E881}{2} \\
    Closedness (Sec.~\ref{sec:lod3}) & \ev{E900}{0} & \ev{E900}{0} & \ev{E901}{0} & \ev{E901}{0} \\
    Insertion (Sec.~\ref{sec:lod3}) & \ev{E900}{0} & \ev{E900}{0} & \ev{E883}{1} & \ev{E883}{1} \\
    \bottomrule
  \end{tabular}
\end{table}

\section{Further selected fa\c{c}ades}
\label{app:selected}
\begin{figure}[p]
  \centering
  \includegraphics[width=0.7\linewidth]{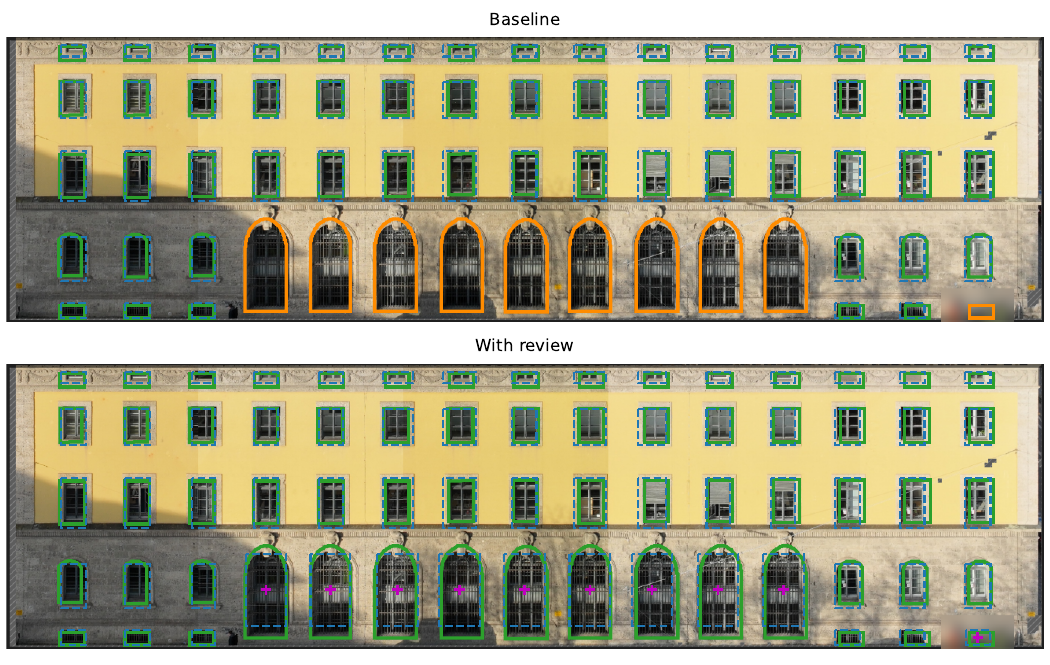}\\[-0.5ex]
  {\small (a)}\\[0.5ex]
  \includegraphics[width=0.7\linewidth]{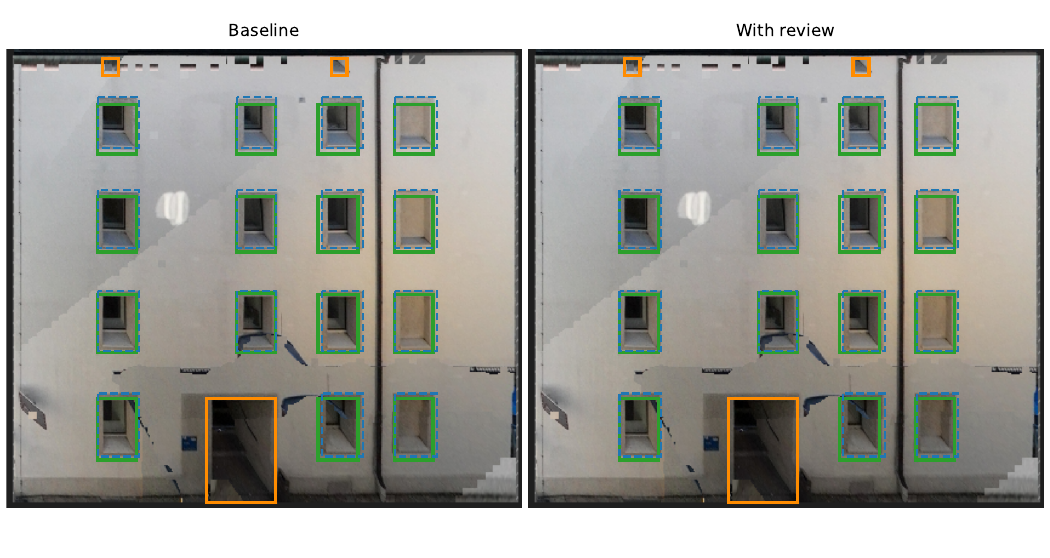}\\[-0.5ex]
  {\small (b)}
  \caption{Baseline and with review on two further selected fa\c{c}ades, legend as in Fig.~\ref{fig:selected-a}.
  (a) Fa\c{c}ade D25 of building 4959323 (tier good): the baseline misses the arched ground-floor
  windows behind grilles, which the first review adds together with a basement window (bottom right: people
  blurred); true positives rise from \ev{E296}{56} to \ev{E299}{66} of \ev{E298}{66}, predictions from \ev{E297}{56}
  to \ev{E300}{66}.
  (b) Fa\c{c}ade D16 of building 4907518: the review changes nothing. The ground truth models the open passage at the
  bottom as an opening, which the prompt excludes (Sec.~\ref{sec:review}); the two small openings below the eaves
  remain missed. True positives \ev{E306}{15} $\rightarrow$ \ev{E309}{15} of \ev{E308}{18}, predictions
  \ev{E307}{15} $\rightarrow$ \ev{E310}{15}. \note{Source as Fig.~\ref{fig:selected-a}. People in (a), bottom right, are blurred (BLUR in selected\_walls.py); check the other panels before submission.}}
  \label{fig:selected-b}
\end{figure}

Fig.~\ref{fig:selected-b} shows two further selected fa\c{c}ades, drawn as in Fig.~\ref{fig:selected-a}.

\section{Openings the review adds in the plinth}
\label{app:plinth}
Table~\ref{tab:plinth} lists what the review adds on the five test fa\c{c}ades C03, C04, C05, C07 and C08
(Sec.~\ref{sec:exp-main}) and on the development fa\c{c}ade D13. On the five test fa\c{c}ades, each review adds
\ev{E992}{16} openings, the same number on each fa\c{c}ade in every review, and none of them matches a ground-truth
opening. On C07 each review also deletes \ev{E993}{one} false positive of the baseline, a box on the pilaster strip
with the house number and a sign; the net change is the \ev{E758}{15} false positives of Sec.~\ref{sec:exp-main}.
The review makes no other edit on these fa\c{c}ades.

\begin{figure}[p]
  \centering
  \includegraphics[width=0.49\linewidth]{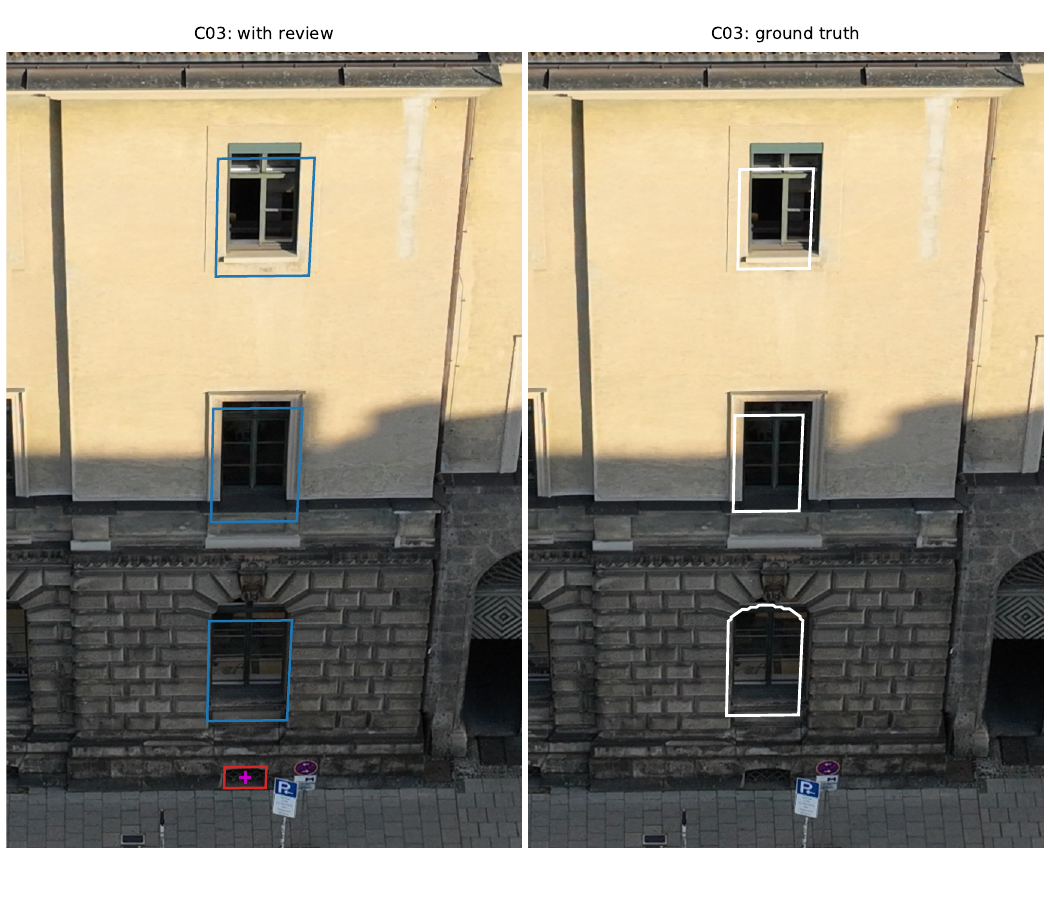}\hfill
  \includegraphics[width=0.49\linewidth]{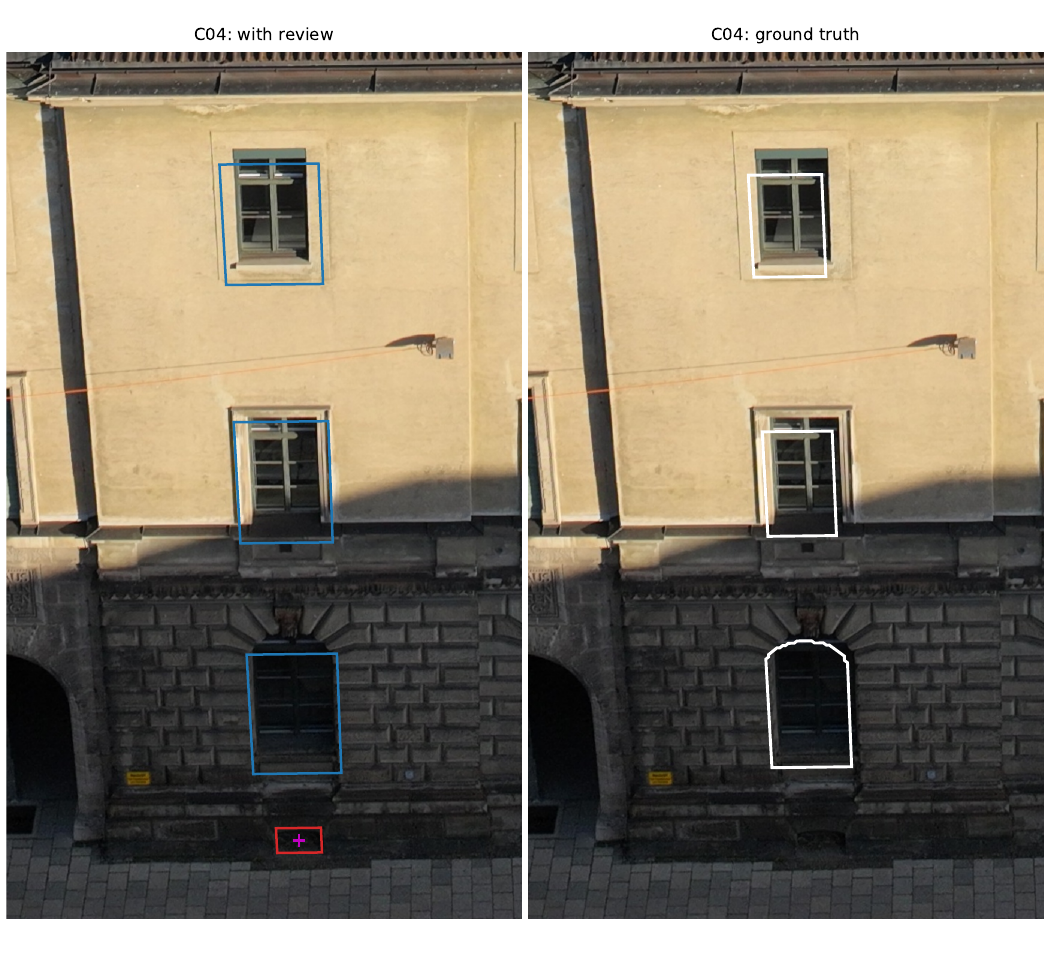}\\[-0.5ex]
  \makebox[0.49\linewidth]{\small (a)}\hfill\makebox[0.49\linewidth]{\small (b)}\\[0.5ex]
  \includegraphics[width=0.55\linewidth]{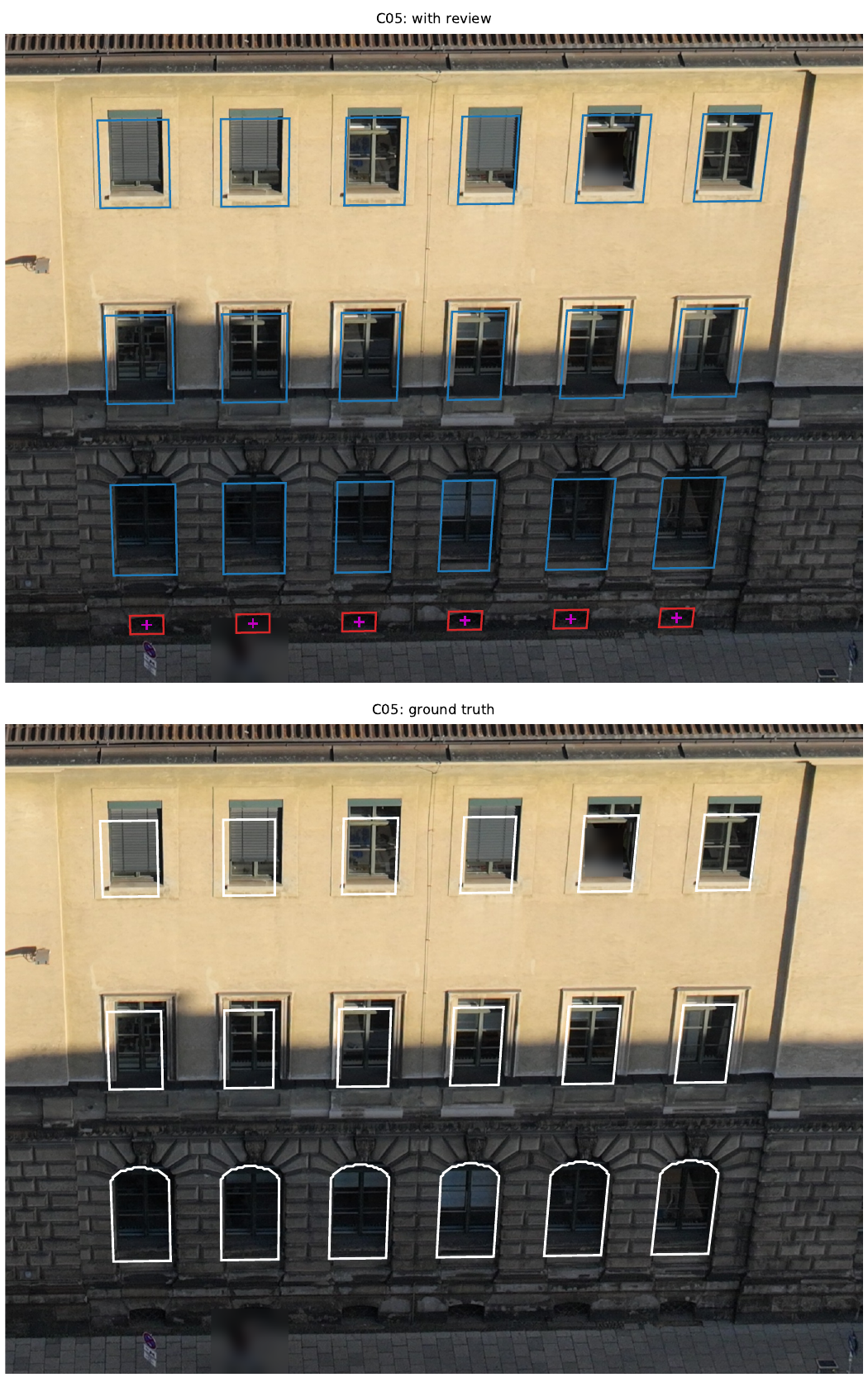}\\[-0.5ex]
  {\small (c)}
  \caption{With review (left or top) and ground truth (right or bottom) on fa\c{c}ades (a) C03, (b) C04 and (c) C05
  of building 4906972, drawn on one original oblique UAV image per fa\c{c}ade; first review. The openings are placed
  on the wall plane and projected into the image with its camera, so they mark the openings at the fa\c{c}ade
  surface; the image is not rectified or warped. Predictions with review: matched blue, false red; $+$: opening added
  by the review. Ground-truth openings: white. Every opening the review adds lies in the plinth, where the ground
  truth has none. Numbers per review: Table~\ref{tab:plinth}.
  \note{Drawn by notes/figure-drafts/src/selected\_oblique32.py in the image b3d/facade (image choice: among the views selected for the wall, the one that contains the whole wall with the best angle and resolution; runs and images in paper/figures/oblique32/O\_selected\_oblique.json). People blurred in (c) (a pedestrian at the bottom, a person behind a top-floor window); checked by eye 2026-12-11; credit TUM2TWIN, CC BY 4.0.}}
  \label{fig:plinth-a}
\end{figure}

\begin{figure}[p]
  \centering
  \includegraphics[width=0.8\linewidth]{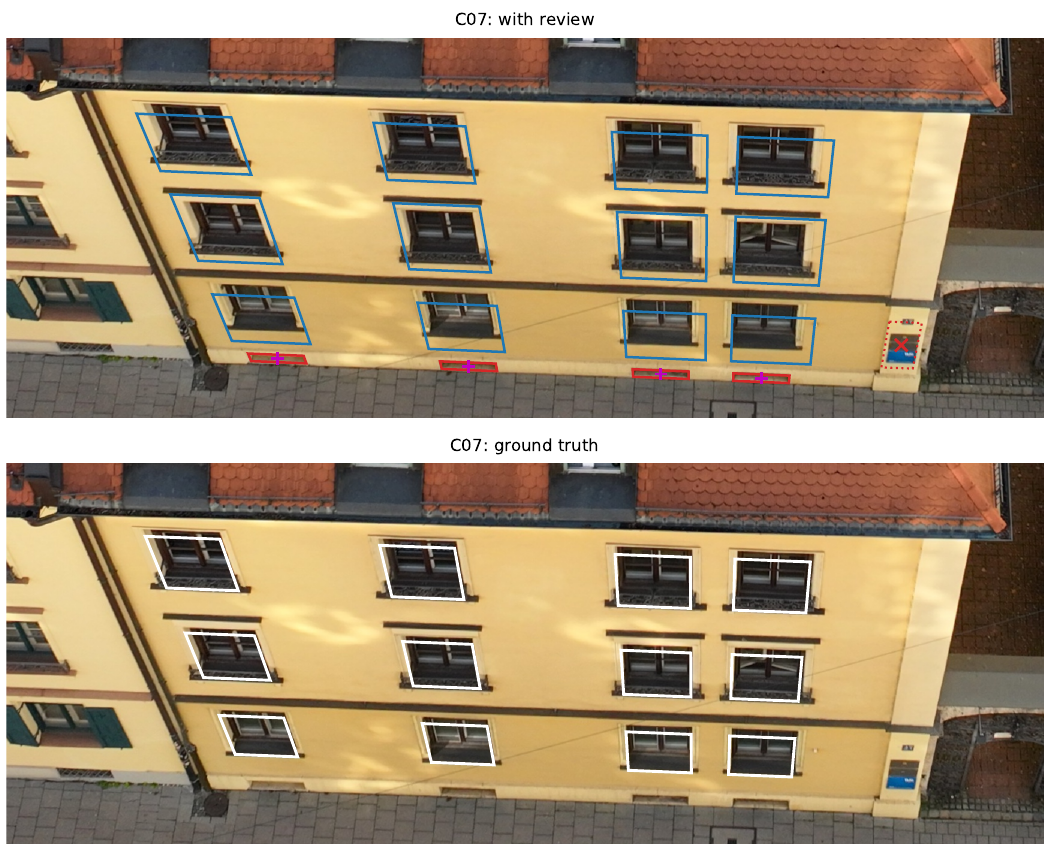}\\[-0.5ex]
  {\small (a)}\\[0.5ex]
  \includegraphics[width=0.8\linewidth]{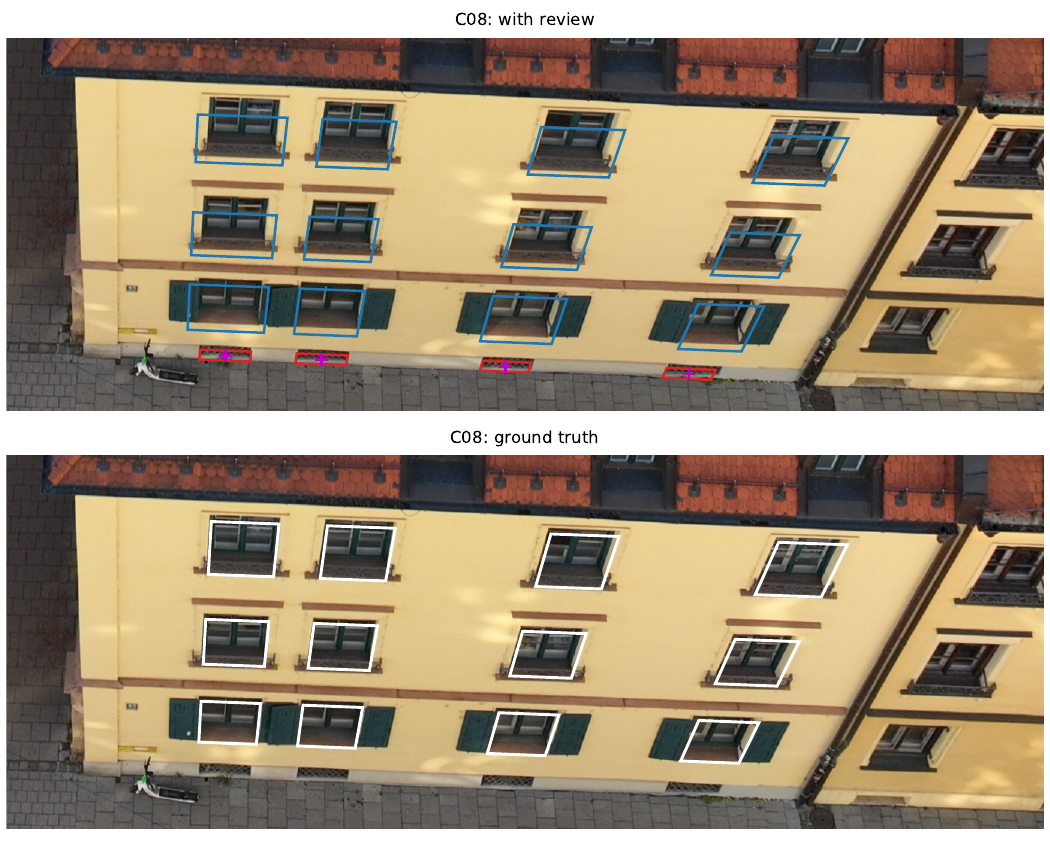}\\[-0.5ex]
  {\small (b)}
  \caption{With review (top) and ground truth (bottom) on fa\c{c}ades (a) C07 of building 4907516 and (b) C08 of
  building 4907517, drawn as in Fig.~\ref{fig:plinth-a}; first review. In (a), the dotted box marked $\times$ is the
  baseline box on the house-number and sign plate of the pilaster strip that the review deletes.
  \note{Source as Fig.~\ref{fig:plinth-a}.}}
  \label{fig:plinth-b}
\end{figure}

All additions are windows, added with \texttt{add\_rel} or \texttt{add\_row} (Sec.~\ref{sec:review}), since no
detected opening lies in the plinth to refer to. They are small (\ev{E994}{0.80}--\ev{E995}{1.00}~m wide), sit
just above the wall bottom, one below each window column of the ground floor, and the model marks every one as
observed, not inferred (Figs.~\ref{fig:plinth-a} and~\ref{fig:plinth-b}). Its reasons name basement windows or grilles in the plinth, for example on C08: ``Four grilled
basement openings are clearly visible at the plinth under each window axis, and none has a box.'' The selection admits fa\c{c}ades whose ground truth may lack openings in the plinth
(Sec.~\ref{sec:eval-select}), so these additions are false positives against the ground truth; whether the openings
exist has not been checked.

\begin{table}[h]
  \centering
  \caption{Openings added by the three reviews on fa\c{c}ades C03--C08 (test) and D13 (development). Additions:
  number per review (1 / 2 / 3); all of them are false positives against the ground truth. Width, bottom and top of
  the added openings in metres, bottom and top above the wall bottom, and the confidence the model gives: range over
  all additions of the three reviews.}
  \label{tab:plinth}
  \small
  \begin{tabular}{llccccc}
    \toprule
    Fa\c{c}ade & Building & Additions & Width & Bottom & Top & Confidence \\
    \midrule
    C03 & 4906972 & \ev{E962}{1 / 1 / 1} & \ev{E963}{0.80} & \ev{E964}{0.20} & \ev{E965}{0.75--0.80} & \ev{E966}{0.45--0.55} \\
    C04 & 4906972 & \ev{E967}{1 / 1 / 1} & \ev{E968}{0.80} & \ev{E969}{0.20} & \ev{E970}{0.75--0.80} & \ev{E971}{0.45--0.55} \\
    C05 & 4906972 & \ev{E972}{6 / 6 / 6} & \ev{E973}{0.80} & \ev{E974}{0.10--0.20} & \ev{E975}{0.70--0.80} & \ev{E976}{0.50--0.55} \\
    C07 & 4907516 & \ev{E977}{4 / 4 / 4} & \ev{E978}{0.95--1.00} & \ev{E979}{0.18--0.25} & \ev{E980}{0.55--0.60} & \ev{E981}{0.50--0.55} \\
    C08 & 4907517 & \ev{E982}{4 / 4 / 4} & \ev{E983}{0.90--0.92} & \ev{E984}{0.15--0.35} & \ev{E985}{0.60--0.75} & \ev{E986}{0.60--0.75} \\
    \midrule
    D13 & 4907507 & \ev{E987}{8 / 8 / 0} & \ev{E988}{0.90} & \ev{E989}{0.22--0.25} & \ev{E990}{0.68--0.75} & \ev{E991}{0.60} \\
    \bottomrule
  \end{tabular}
\end{table}

\section{Division of a building into requests}
\label{app:requests}
A building is reviewed in one request if at most \ev{E384}{10} of its walls have a view or a rectified
fa\c{c}ade, the input has at most \ev{E385}{40} images, and a window of \ev{E387}{1.2}~m width is at least
\ev{E386}{20} pixels wide in the best oblique image of each fa\c{c}ade orientation. Otherwise it is reviewed in the two
stages of Sec.~\ref{sec:review}. The images of the first stage are reduced to at most \ev{E388}{1000} pixels per side.
The requests of the second stage contain the top view, and the oblique images and rectified fa\c{c}ades of the walls of one
fa\c{c}ade orientation. The prompt asks to keep the storey lines of the first stage unless the images clearly contradict
them.

\section{Liberal thresholds}
\label{app:liberal}
Among the combinations allowed by the rule of Sec.~\ref{sec:exp-liberal}, the comparison point (box threshold 0.20,
$S_{\min}=0.25$) has an F1 of \ev{E523}{0.901} on the development fa\c{c}ades, one true positive above the baseline
(\ev{E518}{459} against \ev{E601}{458}), which decides between it and the combinations with the same F1 after rounding.
On the development fa\c{c}ades, recall reaches at most \ev{E602}{0.886} (box threshold 0.20, $S_{\min}=0.15$,
\ev{E603}{512} predictions), and at the lowest thresholds precision falls to \ev{E604}{0.808} at a recall of
\ev{E605}{0.871}. Over all fa\c{c}ades, F1 ranges from \ev{E607}{0.844} to \ev{E608}{0.903}. At the lowest thresholds,
the matched openings are also placed slightly worse (SQ \ev{E610}{0.699} against \ev{E609}{0.709} at the baseline
thresholds). Table~\ref{tab:liberal} gives all combinations.

\begin{table}[!htb]
  \centering
  \caption{Baseline with lower thresholds (Sec.~\ref{sec:exp-liberal}) on the selected fa\c{c}ades of development and test
  buildings, and F1 on all. Box: box threshold of the detector; $S_{\min}$: minimum support of the fusion. The first
  row is the baseline; the comparison point is marked with $\ast$.}
  \label{tab:liberal}
  \small
  \setlength{\tabcolsep}{3.5pt}
  \begin{tabular}{llrrrrrrrrr}
    \toprule
    & & \multicolumn{4}{c}{Development} & \multicolumn{4}{c}{Test} & All \\
    \cmidrule(lr){3-6}\cmidrule(lr){7-10}
    Box & $S_{\min}$ & Pred. & P & R & F1 & Pred. & P & R & F1 & F1 \\
    \midrule
    0.25 & 0.25 & \ev{E611}{491} & \ev{E612}{0.933} & \ev{E613}{0.871} & \ev{E614}{0.901} & \ev{E615}{197} & \ev{E616}{0.939} & \ev{E617}{0.860} & \ev{E618}{0.898} & \ev{E619}{0.900} \\
    0.25 & 0.15 & \ev{E620}{501} & \ev{E621}{0.920} & \ev{E622}{0.876} & \ev{E623}{0.898} & \ev{E624}{209} & \ev{E625}{0.928} & \ev{E626}{0.902} & \ev{E627}{0.915} & \ev{E608}{0.903} \\
    0.25 & 0.05 & \ev{E628}{513} & \ev{E629}{0.889} & \ev{E630}{0.867} & \ev{E631}{0.878} & \ev{E632}{219} & \ev{E633}{0.913} & \ev{E606}{0.930} & \ev{E634}{0.922} & \ev{E635}{0.891} \\
    0.20 & 0.25$^\ast$ & \ev{E519}{493} & \ev{E521}{0.931} & \ev{E522}{0.873} & \ev{E523}{0.901} & \ev{E536}{203} & \ev{E538}{0.931} & \ev{E539}{0.879} & \ev{E540}{0.904} & \ev{E552}{0.902} \\
    0.20 & 0.15 & \ev{E603}{512} & \ev{E636}{0.910} & \ev{E602}{0.886} & \ev{E637}{0.898} & \ev{E638}{212} & \ev{E639}{0.915} & \ev{E640}{0.902} & \ev{E641}{0.909} & \ev{E642}{0.901} \\
    0.20 & 0.05 & \ev{E643}{536} & \ev{E644}{0.866} & \ev{E645}{0.882} & \ev{E646}{0.874} & \ev{E647}{222} & \ev{E648}{0.896} & \ev{E649}{0.926} & \ev{E650}{0.911} & \ev{E651}{0.885} \\
    0.15 & 0.25 & \ev{E652}{491} & \ev{E653}{0.933} & \ev{E654}{0.871} & \ev{E655}{0.901} & \ev{E656}{201} & \ev{E657}{0.935} & \ev{E658}{0.874} & \ev{E659}{0.904} & \ev{E660}{0.902} \\
    0.15 & 0.15 & \ev{E661}{527} & \ev{E662}{0.880} & \ev{E663}{0.882} & \ev{E664}{0.881} & \ev{E665}{215} & \ev{E666}{0.916} & \ev{E667}{0.916} & \ev{E668}{0.916} & \ev{E669}{0.891} \\
    0.15 & 0.05 & \ev{E670}{554} & \ev{E671}{0.830} & \ev{E672}{0.875} & \ev{E673}{0.852} & \ev{E674}{229} & \ev{E675}{0.873} & \ev{E676}{0.930} & \ev{E677}{0.901} & \ev{E678}{0.866} \\
    0.10 & 0.25 & \ev{E679}{487} & \ev{E680}{0.934} & \ev{E681}{0.865} & \ev{E682}{0.898} & \ev{E683}{201} & \ev{E684}{0.935} & \ev{E685}{0.874} & \ev{E686}{0.904} & \ev{E687}{0.900} \\
    0.10 & 0.15 & \ev{E688}{528} & \ev{E689}{0.879} & \ev{E690}{0.882} & \ev{E691}{0.880} & \ev{E692}{215} & \ev{E693}{0.921} & \ev{E694}{0.921} & \ev{E695}{0.921} & \ev{E696}{0.892} \\
    0.10 & 0.05 & \ev{E697}{567} & \ev{E604}{0.808} & \ev{E605}{0.871} & \ev{E698}{0.838} & \ev{E699}{233} & \ev{E700}{0.824} & \ev{E701}{0.893} & \ev{E702}{0.857} & \ev{E607}{0.844} \\
    \bottomrule
  \end{tabular}
\end{table}

\section{Prompt and output of the review for one building}
\label{app:prompt}
\begin{figure}[!htb]
  \centering
  \includegraphics[height=0.3\textheight]{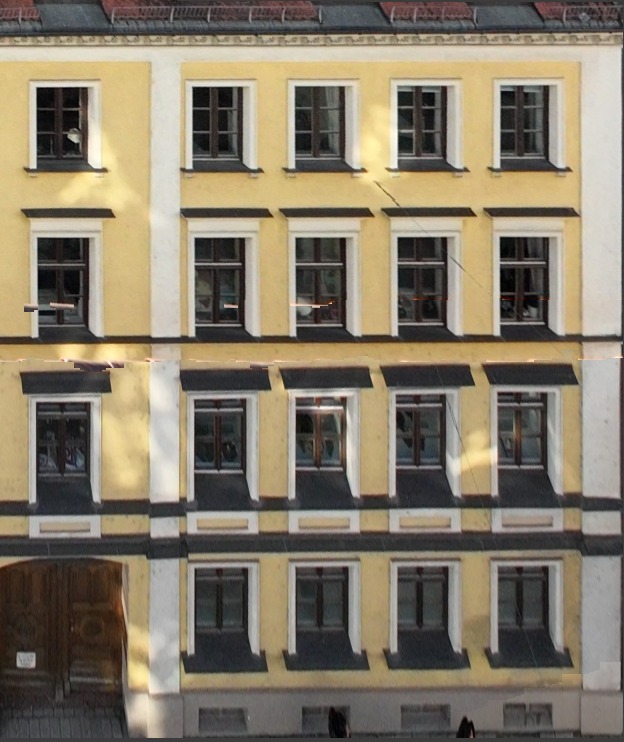}\hspace{1em}
  \includegraphics[height=0.3\textheight]{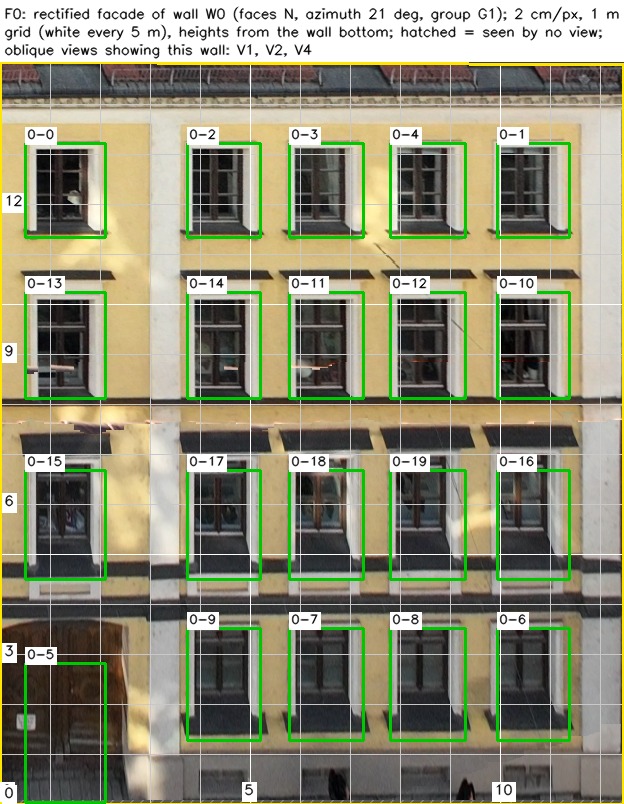}\\[0.5ex]
  {\small (a) fa\c{c}ade F0 (wall W0): clean and annotated}\\[1ex]
  \includegraphics[height=0.3\textheight]{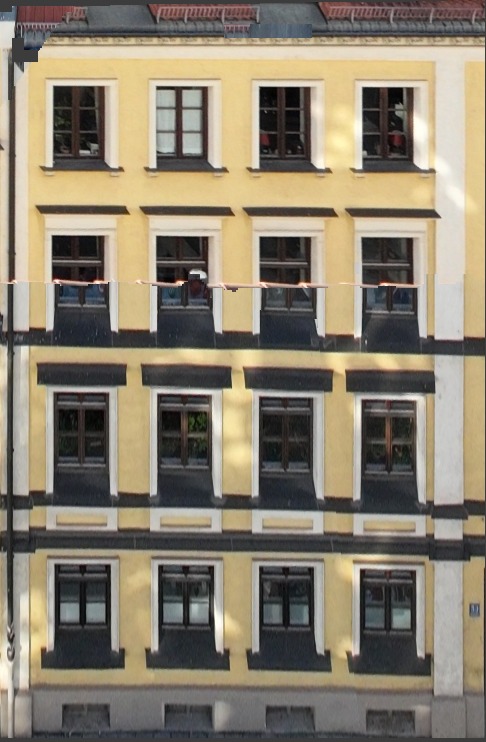}\hspace{1em}
  \includegraphics[height=0.3\textheight]{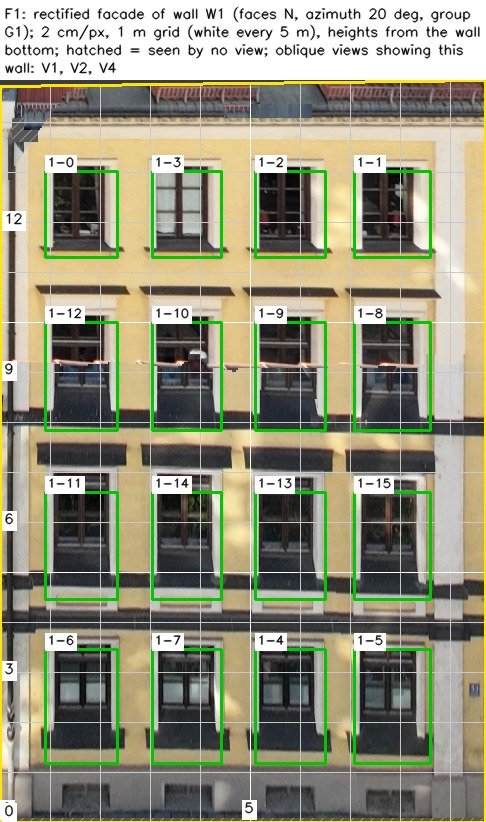}\\[0.5ex]
  {\small (b) fa\c{c}ade F1 (wall W1): clean and annotated}
  \caption{Rectified images of two fa\c{c}ades in the package sent to the MLLM for building 4907507, unchanged. The annotated
  version has the metric grid and the fused openings with their ids (green); F0 is the wall of
  Figs.~\ref{fig:views} and~\ref{fig:detect}. \note{Package of vlm.package run d410254a2430fd4c4f2c, prun 20261207T230900Z-dfad96 (files identical, checked 2026-12-08), copied by notes/figure-drafts/src/prompt\_listing.py. Small dark shapes at the bottom of F0 may be people: check before submission; credit TUM2TWIN, CC BY 4.0.}}
  \label{fig:prompt-facades}
\end{figure}

This appendix gives the complete prompt of the review for building 4907507, the building of Figs.~\ref{fig:views} and~\ref{fig:detect}, and
the answer of the MLLM in the first review. \note{Regenerated 2026-12-08 by notes/figure-drafts/src/prompt\_listing.py from openings.vlm run 3fa56e14a374f3690650 of prun 20261207T230900Z-dfad96 (development buildings, v4).} The prompt consists of a system prompt, which is the same for all buildings, and of a task, which is assembled by code for
each building: a text with the tables of the walls and of the fused openings, followed by the images, each with its
caption. The building is reviewed in one request. The texts are reproduced verbatim; \texttt{<image ...>} marks the
position of an image. The answer has to follow a JSON schema, which is sent with the request
and is also the same for all buildings. The answer is given in full; of the schema and the answer only the line breaks
are changed here. The answer describes the building and its walls and lists the proposed edits of each wall.
Fig.~\ref{fig:prompt-facades} shows the rectified images of two of the fa\c{c}ades in the package.

\subsection*{System prompt}
\begin{lstlisting}[style=prompt]
You review the facade openings of one building in a semi-automatic LOD3 reconstruction from UAV imagery. Openings are windows and doors only (see "What counts as an opening"). Your job is to understand the building from several images and then describe its facades and, when asked, propose structural edits to the current openings. The geometry is computed by tools from your answer, so you never give free pixel or metric coordinates except where a field explicitly asks for metres.

# What you receive

- NADIR: a near-vertical UAV image of the whole building, or a true orthophoto from the photogrammetric point cloud (north up) when no single image covers it. The annotated version shows each LoD2 wall as a coloured line at the eave with its id (W123), coloured by orientation group, plus a north arrow and a 10 m scale bar. Use it as the map of the building.
- V1, V2, ...: oblique UAV images cropped to the building, one or two per facade orientation. Each comes twice:
  - clean: the image only;
  - annotated: yellow outlines of the visible parts of the building's LoD2 walls with their ids (W123); grey hatching where something in front of the wall (tree, vehicle, other building, canopy) hides it, according to the photogrammetric depth; and, in tasks with current openings, the current openings as green boxes (detected) or orange boxes (filled in by a regularity rule), labelled "<wall>-<k>".
- F<wall>: rectified facade images of a wall at 2 cm per pixel, assembled from the best views per pixel. Seen from outside; u runs from the wall's left end, v from the wall bottom, in metres; light grid lines every 1 m, white every 5 m. Grey hatching = no image saw that part. The clean version has no overlays. Long walls are split into parts (F<wall>_p1, _p2) with their u range in the caption.
- Tables: the walls (id, orientation group, compass direction it faces, length, height, the views that show it and their occluded share) and, in tasks with current openings, every opening with its size and position in metres.

# How to read the LoD2

- The LoD2 is a simplified model. Its walls are planes; one real facade can be split into several LoD2 walls, including horizontal strips (a wall that covers only the upper or lower part of a facade). Opening ids always belong to the wall they are labelled with.
- Where the real facade leaves the LoD2 plane (arcades, recessed ground floors, setbacks, balconies, bay windows), the rectified image is distorted or doubled. Trust the perspective views V there, and say so in the description.
- Walls facing a courtyard or a neighbour may have no usable view. Do not invent openings for walls you cannot see.

# What counts as an opening

- An opening is a window or a door in the wall surface: a hole in the wall that is closed by glazing, a frame, a door leaf or a grille. This includes basement windows and their grilles, shop windows, entrance doors and garage doors.
- Not openings: open arcades, passages and gateways through the building, loggias and open balconies, recessed entrances seen as a whole (the door at the back of the recess is an opening, the recess is not), blind or painted windows, ventilation louvres in a plain wall, and anything in front of the facade.
- An existing box on something that is not an opening is a false opening: delete it. Never use it as the reference of add_like or resize_like.
- If you cannot tell whether something is an opening (for example a dark arch that may be glazed or open), leave it as it is and say so in the description.

# Evidence rules

1. An opening is "observed" only if at least one image shows it clearly. Name the views you rely on.
2. Mark an opening "inferred" when you conclude it from the regular pattern of the facade although no image shows it (for example behind a tree, in a hatched area). Inferred openings are allowed only inside hidden (hatched) or unseen areas, and only where the surrounding pattern is regular on both sides or above and below.
3. A visible plain wall area has no opening. Never fill a visible blank area to complete a pattern.
4. Ground floors, staircases (often windows at half-storey heights), gables, firewalls and walls next to neighbours often break the pattern of the upper storeys. Do not extend upper-storey rules into them without evidence.
5. Before you add anything, check the current openings: a window that already has a box (perhaps slightly shifted) needs no addition. Small position offsets of existing boxes are not your concern.
6. False detections typically sit on things in front of or next to the facade: canopies, awnings, shop signs, neighbouring roofs, lower building wings, parked vehicles, reflections. A box that covers two windows, or a sliver at a wall split, is also an error.
7. Propose an edit when the images support it; leave it when the evidence is weak. Give a confidence between 0 and 1.
8. Be consistent: every missing or false opening that you mention in a wall description must appear as an edit, unless the description says why you leave it. Rows of type arcade_bay, blank or other only describe the facade; they never call for added openings.

# Output

Answer only with the JSON object of the given schema.

- building: plan shape; number of storeys above ground; the storey lines that are common to the building (bottom and top of the window band of each storey, in metres above the wall bottom, from the rectified images or the opening table); a short description per orientation group (style, window types, ground floor); groups of walls that share the same layout; notes (for example parts of the LoD2 that do not match the building).
- walls: one entry per wall of the task, each with its description, rows and edits. visibility: good / partial / poor / none. A short description. rows: one entry per storey band you can describe, bottom to top, with the opening type, the band's v range, the typical opening width, the u positions of the opening centres in metres from the wall's left end (read them from the 1 m grid of the rectified image; leave the list empty if the wall has no rectified image or you cannot read them), the count, and whether the row is observed or inferred.
- edits: part of each wall entry, right after its rows; write the edits for that wall there, so that what the description says is missing or wrong is fixed in the same entry. Only in tasks that say edits are allowed; otherwise empty lists. Edits refer to existing openings of their wall by number (label "178-12" = wall 178, id 12; the wall is given by the entry):
  - delete {wall, id}: remove a false opening.
  - class {wall, id, to}: change window <-> door. A door is an entrance with a door leaf, reaching the ground or a step; it is extended down to the wall bottom.
  - merge {wall, ids}: several boxes are one opening.
  - add_like {wall, like, u_of, v_of}: a missing opening with the size and class of opening `like`, horizontally centred on opening `u_of` and vertically spanning opening `v_of`. like and v_of should be in the same row, like and u_of in the same column of the same wall.
  - add_rel {wall, u_of or u_m, w_m, v_m}: only when no opening of the same row exists to refer to (for example basement windows). v_m = [bottom, top] in metres above the wall bottom; u_m = [left, right] in metres from the wall's left end, or u_of + w_m.
  - resize_like {wall, id, like}: opening id has the wrong size; give it the size of opening `like` (kept centred).
  - add_row {wall, u_centers_m, w_m, v_m, to}: a whole row of missing openings of one type and size, for a wall or storey without boxes to refer to. Read the centres (metres from the wall's left end), the width and v_m = [bottom, top] from the 1 m grid of the rectified image; `to` = window or door. Only observed openings, one edit per row and type.
  Each edit has evidence (observed / inferred), the views it relies on, conf and a short why. Unused fields: -1 for numbers, "none" for `to`, empty lists for lists.
- Everywhere: use -1 for a number you cannot give.
\end{lstlisting}

\subsection*{Task for building 4907507}
\begin{lstlisting}[style=prompt]
Building 4907507 (TUM city campus, Munich; UAV images of 2024-12-17).
Task: single 'full', walls W0, W1, W3, W5, W6, W7.
Edits are allowed, for the walls of this task only.

## Walls
| wall | group | faces (azimuth) | length m | height m | seen in views (occluded share) | rectified |
|---|---|---|---|---|---|---|
| W0 | G1 | N (21) | 12.5 | 14.8 | V1 (0%), V2 (0%), V4 (2%) | F0 |
| W1 | G1 | N (20) | 9.7 | 14.8 | V1 (0%), V2 (0%), V4 (0%) | F1 |
| W3 | G2 | E (111) | 6.3 | 21.2 | none | F3 |
| W5 | G4 | W (291) | 6.4 | 21.2 | V1 (0%), V2 (0%) | F5 |
| W6 | G4 | W (291) | 6.5 | 21.2 | none | F6 |
| W7 | G2 | E (111) | 6.5 | 21.2 | V1 (0%), V2 (0%) | F7 |

## Current openings
u from the wall's left end (seen from outside), v from the wall bottom, metres

| id | class | u left | u right | v bottom | v top | width | height | views |
|---|---|---|---|---|---|---|---|---|
| 0-0 | window | 0.51 | 2.11 | 11.32 | 13.20 | 1.60 | 1.89 | 4 |
| 0-1 | window | 9.96 | 11.39 | 11.32 | 13.20 | 1.43 | 1.89 | 4 |
| 0-2 | window | 3.75 | 5.22 | 11.32 | 13.20 | 1.47 | 1.89 | 4 |
| 0-3 | window | 5.80 | 7.28 | 11.32 | 13.20 | 1.48 | 1.89 | 4 |
| 0-4 | window | 7.81 | 9.31 | 11.32 | 13.20 | 1.49 | 1.89 | 4 |
| 0-5 | door | 0.51 | 2.11 | 0.02 | 2.81 | 1.60 | 2.79 | 2 |
| 0-6 | window | 9.96 | 11.39 | 1.27 | 3.49 | 1.43 | 2.23 | 2 |
| 0-7 | window | 5.80 | 7.28 | 1.27 | 3.49 | 1.48 | 2.23 | 2 |
| 0-8 | window | 7.81 | 9.31 | 1.27 | 3.49 | 1.49 | 2.23 | 2 |
| 0-9 | window | 3.75 | 5.22 | 1.27 | 3.49 | 1.47 | 2.23 | 2 |
| 0-10 | window | 9.96 | 11.39 | 8.11 | 10.23 | 1.43 | 2.12 | 4 |
| 0-11 | window | 5.80 | 7.28 | 8.11 | 10.23 | 1.48 | 2.12 | 4 |
| 0-12 | window | 7.81 | 9.31 | 8.11 | 10.23 | 1.49 | 2.12 | 4 |
| 0-13 | window | 0.51 | 2.11 | 8.11 | 10.23 | 1.60 | 2.12 | 4 |
| 0-14 | window | 3.75 | 5.22 | 8.11 | 10.23 | 1.47 | 2.12 | 4 |
| 0-15 | window | 0.51 | 2.11 | 4.49 | 6.66 | 1.60 | 2.17 | 2 |
| 0-16 | window | 9.96 | 11.39 | 4.49 | 6.66 | 1.43 | 2.17 | 2 |
| 0-17 | window | 3.75 | 5.22 | 4.49 | 6.66 | 1.47 | 2.17 | 2 |
| 0-18 | window | 5.80 | 7.28 | 4.49 | 6.66 | 1.48 | 2.17 | 2 |
| 0-19 | window | 7.81 | 9.31 | 4.49 | 6.66 | 1.49 | 2.17 | 2 |
| 1-0 | window | 0.92 | 2.35 | 11.28 | 13.01 | 1.43 | 1.73 | 3 |
| 1-1 | window | 7.10 | 8.61 | 11.28 | 13.01 | 1.51 | 1.73 | 3 |
| 1-2 | window | 5.11 | 6.50 | 11.28 | 13.01 | 1.40 | 1.73 | 3 |
| 1-3 | window | 3.04 | 4.43 | 11.28 | 13.01 | 1.39 | 1.73 | 3 |
| 1-4 | window | 5.11 | 6.50 | 1.16 | 3.44 | 1.40 | 2.28 | 2 |
| 1-5 | window | 7.10 | 8.61 | 1.16 | 3.44 | 1.51 | 2.28 | 2 |
| 1-6 | window | 0.92 | 2.35 | 1.16 | 3.44 | 1.43 | 2.28 | 2 |
| 1-7 | window | 3.04 | 4.43 | 1.16 | 3.44 | 1.39 | 2.28 | 2 |
| 1-8 | window | 7.10 | 8.61 | 7.83 | 9.98 | 1.51 | 2.15 | 3 |
| 1-9 | window | 5.11 | 6.50 | 7.83 | 9.98 | 1.40 | 2.15 | 3 |
| 1-10 | window | 3.04 | 4.43 | 7.83 | 9.98 | 1.39 | 2.15 | 3 |
| 1-11 | window | 0.92 | 2.35 | 4.43 | 6.58 | 1.43 | 2.15 | 2 |
| 1-12 | window | 0.92 | 2.35 | 7.83 | 9.98 | 1.43 | 2.15 | 2 |
| 1-13 | window | 5.11 | 6.50 | 4.43 | 6.58 | 1.40 | 2.15 | 2 |
| 1-14 | window | 3.04 | 4.43 | 4.43 | 6.58 | 1.39 | 2.15 | 2 |
| 1-15 | window | 7.10 | 8.61 | 4.43 | 6.58 | 1.51 | 2.15 | 2 |

NADIR: UAV image DJI_20241217084649_0128_D.JPG, near-vertical view of the whole building; annotated: wall ids at the eave line, coloured by orientation group, north arrow, 10 m scale bar [annotated]
<image NADIR_annotated.jpg>
NADIR: UAV image DJI_20241217084649_0128_D.JPG, near-vertical view of the whole building; annotated: wall ids at the eave line, coloured by orientation group, north arrow, 10 m scale bar [clean]
<image NADIR_clean.jpg>
V1: oblique image DJI_20241217102048_0023_D.JPG, camera looking S (azimuth 194 deg, 40 deg below horizontal), showing group G1 (walls facing N); crop 3345x1077 px of the full image, scaled x0.77 [clean]
<image V1_clean.jpg>
V1: oblique image DJI_20241217102048_0023_D.JPG, camera looking S (azimuth 194 deg, 40 deg below horizontal), showing group G1 (walls facing N); crop 3345x1077 px of the full image, scaled x0.77 [annotated]
<image V1_annotated.jpg>
V2: oblique image DJI_20241217102511_0008_D.JPG, camera looking W (azimuth 266 deg, 49 deg below horizontal), showing group G1 (walls facing N); crop 1715x1960 px of the full image, scaled x1.00 [clean]
<image V2_clean.jpg>
V2: oblique image DJI_20241217102511_0008_D.JPG, camera looking W (azimuth 266 deg, 49 deg below horizontal), showing group G1 (walls facing N); crop 1715x1960 px of the full image, scaled x1.00 [annotated]
<image V2_annotated.jpg>
V3: oblique image DJI_20241217103459_0039_D.JPG, camera looking W (azimuth 285 deg, 10 deg below horizontal), showing group G2 (walls facing E); crop 614x942 px of the full image, scaled x1.00 [clean]
<image V3_clean.jpg>
V3: oblique image DJI_20241217103459_0039_D.JPG, camera looking W (azimuth 285 deg, 10 deg below horizontal), showing group G2 (walls facing E); crop 614x942 px of the full image, scaled x1.00 [annotated]
<image V3_annotated.jpg>
V4: oblique image DJI_20241217095359_0002_D.JPG, camera looking E (azimuth 112 deg, 52 deg below horizontal), showing group G4 (walls facing W); crop 1285x1116 px of the full image, scaled x1.00 [clean]
<image V4_clean.jpg>
V4: oblique image DJI_20241217095359_0002_D.JPG, camera looking E (azimuth 112 deg, 52 deg below horizontal), showing group G4 (walls facing W); crop 1285x1116 px of the full image, scaled x1.00 [annotated]
<image V4_annotated.jpg>
F0: rectified facade of wall W0 (faces N, azimuth 21 deg, group G1); 2 cm/px, 1 m grid (white every 5 m), heights from the wall bottom; hatched = seen by no view; oblique views showing this wall: V1, V2, V4 [clean]
<image F0_clean.jpg>
F0: rectified facade of wall W0 (faces N, azimuth 21 deg, group G1); 2 cm/px, 1 m grid (white every 5 m), heights from the wall bottom; hatched = seen by no view; oblique views showing this wall: V1, V2, V4 [annotated]
<image F0_annotated.jpg>
F1: rectified facade of wall W1 (faces N, azimuth 20 deg, group G1); 2 cm/px, 1 m grid (white every 5 m), heights from the wall bottom; hatched = seen by no view; oblique views showing this wall: V1, V2, V4 [clean]
<image F1_clean.jpg>
F1: rectified facade of wall W1 (faces N, azimuth 20 deg, group G1); 2 cm/px, 1 m grid (white every 5 m), heights from the wall bottom; hatched = seen by no view; oblique views showing this wall: V1, V2, V4 [annotated]
<image F1_annotated.jpg>
F3: rectified facade of wall W3 (faces E, azimuth 111 deg, group G2); 2 cm/px, 1 m grid (white every 5 m), heights from the wall bottom; hatched = seen by no view; oblique views showing this wall: none [assembled from oblique images without the facade-plane check: parts in front of the wall plane, e.g. balconies, are displaced] [clean]
<image F3_clean.jpg>
F3: rectified facade of wall W3 (faces E, azimuth 111 deg, group G2); 2 cm/px, 1 m grid (white every 5 m), heights from the wall bottom; hatched = seen by no view; oblique views showing this wall: none [assembled from oblique images without the facade-plane check: parts in front of the wall plane, e.g. balconies, are displaced] [annotated]
<image F3_annotated.jpg>
F5: rectified facade of wall W5 (faces W, azimuth 291 deg, group G4); 2 cm/px, 1 m grid (white every 5 m), heights from the wall bottom; hatched = seen by no view; oblique views showing this wall: V1, V2 [assembled from oblique images without the facade-plane check: parts in front of the wall plane, e.g. balconies, are displaced] [clean]
<image F5_clean.jpg>
F5: rectified facade of wall W5 (faces W, azimuth 291 deg, group G4); 2 cm/px, 1 m grid (white every 5 m), heights from the wall bottom; hatched = seen by no view; oblique views showing this wall: V1, V2 [assembled from oblique images without the facade-plane check: parts in front of the wall plane, e.g. balconies, are displaced] [annotated]
<image F5_annotated.jpg>
F6: rectified facade of wall W6 (faces W, azimuth 291 deg, group G4); 2 cm/px, 1 m grid (white every 5 m), heights from the wall bottom; hatched = seen by no view; oblique views showing this wall: none [assembled from oblique images without the facade-plane check: parts in front of the wall plane, e.g. balconies, are displaced] [clean]
<image F6_clean.jpg>
F6: rectified facade of wall W6 (faces W, azimuth 291 deg, group G4); 2 cm/px, 1 m grid (white every 5 m), heights from the wall bottom; hatched = seen by no view; oblique views showing this wall: none [assembled from oblique images without the facade-plane check: parts in front of the wall plane, e.g. balconies, are displaced] [annotated]
<image F6_annotated.jpg>
F7: rectified facade of wall W7 (faces E, azimuth 111 deg, group G2); 2 cm/px, 1 m grid (white every 5 m), heights from the wall bottom; hatched = seen by no view; oblique views showing this wall: V1, V2 [assembled from oblique images without the facade-plane check: parts in front of the wall plane, e.g. balconies, are displaced] [clean]
<image F7_clean.jpg>
F7: rectified facade of wall W7 (faces E, azimuth 111 deg, group G2); 2 cm/px, 1 m grid (white every 5 m), heights from the wall bottom; hatched = seen by no view; oblique views showing this wall: V1, V2 [assembled from oblique images without the facade-plane check: parts in front of the wall plane, e.g. balconies, are displaced] [annotated]
<image F7_annotated.jpg>
Answer with the JSON object.
\end{lstlisting}

\subsection*{Output schema}
\begin{lstlisting}[style=prompt]
{
  "type": "object",
  "additionalProperties": false,
  "required": ["building", "walls"],
  "properties": {
    "building": {
      "type": "object",
      "additionalProperties": false,
      "required": [
        "plan_shape",
        "storeys",
        "storey_lines",
        "facades",
        "same_layout",
        "notes"
      ],
      "properties": {
        "plan_shape": {"type": "string"},
        "storeys": {"type": "integer"},
        "storey_lines": {
          "type": "array",
          "items": {
            "type": "object",
            "additionalProperties": false,
            "required": ["storey", "v_bottom_m", "v_top_m"],
            "properties": {
              "storey": {"type": "integer"},
              "v_bottom_m": {"type": "number"},
              "v_top_m": {"type": "number"}
            }
          }
        },
        "facades": {
          "type": "array",
          "items": {
            "type": "object",
            "additionalProperties": false,
            "required": ["group", "description"],
            "properties": {"group": {"type": "string"}, "description": {"type": "string"}}
          }
        },
        "same_layout": {
          "type": "array",
          "items": {
            "type": "object",
            "additionalProperties": false,
            "required": ["walls", "relation"],
            "properties": {
              "walls": {"type": "array", "items": {"type": "integer"}},
              "relation": {"type": "string"}
            }
          }
        },
        "notes": {"type": "string"}
      }
    },
    "walls": {
      "type": "array",
      "items": {
        "type": "object",
        "additionalProperties": false,
        "required": ["wall", "visibility", "description", "rows", "edits"],
        "properties": {
          "wall": {"type": "integer"},
          "visibility": {"type": "string", "enum": ["good", "partial", "poor", "none"]},
          "description": {"type": "string"},
          "rows": {
            "type": "array",
            "items": {
              "type": "object",
              "additionalProperties": false,
              "required": [
                "storey",
                "type",
                "v_bottom_m",
                "v_top_m",
                "width_m",
                "u_centers_m",
                "count",
                "evidence"
              ],
              "properties": {
                "storey": {"type": "integer"},
                "type": {
                  "type": "string",
                  "enum": [
                    "window",
                    "ribbon_window",
                    "shop_window",
                    "door",
                    "arcade_bay",
                    "basement_window",
                    "dormer",
                    "blank",
                    "other"
                  ]
                },
                "v_bottom_m": {"type": "number"},
                "v_top_m": {"type": "number"},
                "width_m": {"type": "number"},
                "u_centers_m": {"type": "array", "items": {"type": "number"}},
                "count": {"type": "integer"},
                "evidence": {"type": "string", "enum": ["observed", "inferred"]}
              }
            }
          },
          "edits": {
            "type": "array",
            "items": {
              "type": "object",
              "additionalProperties": false,
              "required": [
                "op",
                "id",
                "ids",
                "like",
                "u_of",
                "v_of",
                "to",
                "u_m",
                "u_centers_m",
                "w_m",
                "v_m",
                "evidence",
                "views",
                "conf",
                "why"
              ],
              "properties": {
                "op": {
                  "type": "string",
                  "enum": [
                    "delete",
                    "class",
                    "merge",
                    "add_like",
                    "add_rel",
                    "resize_like",
                    "add_row"
                  ]
                },
                "id": {"type": "integer"},
                "ids": {"type": "array", "items": {"type": "integer"}},
                "like": {"type": "integer"},
                "u_of": {"type": "integer"},
                "v_of": {"type": "integer"},
                "to": {"type": "string", "enum": ["window", "door", "none"]},
                "u_m": {"type": "array", "items": {"type": "number"}},
                "u_centers_m": {"type": "array", "items": {"type": "number"}},
                "w_m": {"type": "number"},
                "v_m": {"type": "array", "items": {"type": "number"}},
                "evidence": {"type": "string", "enum": ["observed", "inferred"]},
                "views": {"type": "array", "items": {"type": "string"}},
                "conf": {"type": "number"},
                "why": {"type": "string"}
              }
            }
          }
        }
      }
    }
  }
}
\end{lstlisting}

\subsection*{Answer of the MLLM for building 4907507}
\begin{lstlisting}[style=prompt]
{
  "building": {
    "plan_shape": "Rectangular mid-terrace block with a street front facing N (LoD2 walls W0 and W1). The other walls of this task (W3, W7 facing E and W5, W6 facing W) are party walls against the adjoining buildings.",
    "storeys": 4,
    "storey_lines": [
      {"storey": 0, "v_bottom_m": 1.2, "v_top_m": 3.5},
      {"storey": 1, "v_bottom_m": 4.45, "v_top_m": 6.65},
      {"storey": 2, "v_bottom_m": 7.85, "v_top_m": 10.2},
      {"storey": 3, "v_bottom_m": 11.3, "v_top_m": 13.15}
    ],
    "facades": [
      {
        "group": "G1",
        "description": "Yellow historicist plastered street facade with white window surrounds, dark sill and cornice bands, and white pilaster strips. It has four full storeys of regular rectangular casement windows, a mansard roof with dormers above, and a grey plinth with small grilled basement windows. A large wooden double entrance door (gateway) sits at the left end of W0."
      },
      {
        "group": "G2",
        "description": "E-facing party walls W3 and W7 against the neighbouring building. No real view of them exists. The rectified images show only a distant church tower with a clock, projected wrongly onto the wall plane."
      },
      {
        "group": "G4",
        "description": "W-facing party walls W5 and W6 against the white neighbouring building. They are not visible; the rectified images show only roofs and dormers of the neighbours."
      }
    ],
    "same_layout": [
      {
        "walls": [0, 1],
        "relation": "Same street facade split in two LoD2 walls; identical storey bands and window types (W0 has 5 axes, W1 has 4)."
      }
    ],
    "notes": "The attic storey lies in the mansard roof (dormers), not on the LoD2 walls. W3, W5, W6 and W7 are 21.2 m high walls toward the neighbours. Their rectified images are filled with unrelated distant content (clock tower, neighbouring roofs), so no openings are derived for them. The W0 door box is narrower than the real wooden gateway (about 0-2.5 m wide, about 3.2 m high); this is left unchanged."
  },
  "walls": [
    {
      "wall": 0,
      "visibility": "good",
      "description": "N street facade, right part with 5 window axes, clearly seen in V1, V2 and F0. All 4 storeys have boxes in every axis. The wooden double entrance door 0-5 at the left end is correct as a door. The grey plinth has small grilled basement windows under the 4 ground-floor windows that have no boxes yet; they are added as one row.",
      "rows": [
        {
          "storey": -1, "type": "basement_window", "v_bottom_m": 0.22, "v_top_m": 0.68,
          "width_m": 0.9, "u_centers_m": [4.45, 6.5, 8.5, 10.6], "count": 4,
          "evidence": "observed"
        },
        {
          "storey": 0, "type": "door", "v_bottom_m": 0.0, "v_top_m": 3.2, "width_m": 2.4,
          "u_centers_m": [1.3], "count": 1, "evidence": "observed"
        },
        {
          "storey": 0, "type": "window", "v_bottom_m": 1.27, "v_top_m": 3.49,
          "width_m": 1.47, "u_centers_m": [4.49, 6.54, 8.56, 10.68], "count": 4,
          "evidence": "observed"
        },
        {
          "storey": 1, "type": "window", "v_bottom_m": 4.49, "v_top_m": 6.66,
          "width_m": 1.5, "u_centers_m": [1.31, 4.49, 6.54, 8.56, 10.68], "count": 5,
          "evidence": "observed"
        },
        {
          "storey": 2, "type": "window", "v_bottom_m": 8.11, "v_top_m": 10.23,
          "width_m": 1.5, "u_centers_m": [1.31, 4.49, 6.54, 8.56, 10.68], "count": 5,
          "evidence": "observed"
        },
        {
          "storey": 3, "type": "window", "v_bottom_m": 11.32, "v_top_m": 13.2,
          "width_m": 1.5, "u_centers_m": [1.31, 4.49, 6.54, 8.56, 10.68], "count": 5,
          "evidence": "observed"
        }
      ],
      "edits": [
        {
          "op": "add_row", "id": -1, "ids": [], "like": -1, "u_of": -1, "v_of": -1,
          "to": "window", "u_m": [], "u_centers_m": [4.45, 6.5, 8.5, 10.6], "w_m": 0.9,
          "v_m": [0.22, 0.68], "evidence": "observed", "views": ["F0", "V1"], "conf": 0.6,
          "why": "Small grilled basement windows in the grey plinth below each ground-floor window axis."
        }
      ]
    },
    {
      "wall": 1,
      "visibility": "good",
      "description": "N street facade, left part with 4 window axes, clearly seen in V1, V2 and F1. All 4 storeys are complete with boxes. The basement windows in the plinth below each axis have no boxes yet and are added as one row.",
      "rows": [
        {
          "storey": -1, "type": "basement_window", "v_bottom_m": 0.25, "v_top_m": 0.75,
          "width_m": 0.9, "u_centers_m": [1.7, 3.76, 5.8, 7.8], "count": 4,
          "evidence": "observed"
        },
        {
          "storey": 0, "type": "window", "v_bottom_m": 1.16, "v_top_m": 3.44,
          "width_m": 1.43, "u_centers_m": [1.64, 3.74, 5.81, 7.86], "count": 4,
          "evidence": "observed"
        },
        {
          "storey": 1, "type": "window", "v_bottom_m": 4.43, "v_top_m": 6.58,
          "width_m": 1.43, "u_centers_m": [1.64, 3.74, 5.81, 7.86], "count": 4,
          "evidence": "observed"
        },
        {
          "storey": 2, "type": "window", "v_bottom_m": 7.83, "v_top_m": 9.98,
          "width_m": 1.43, "u_centers_m": [1.64, 3.74, 5.81, 7.86], "count": 4,
          "evidence": "observed"
        },
        {
          "storey": 3, "type": "window", "v_bottom_m": 11.28, "v_top_m": 13.01,
          "width_m": 1.43, "u_centers_m": [1.64, 3.74, 5.81, 7.86], "count": 4,
          "evidence": "observed"
        }
      ],
      "edits": [
        {
          "op": "add_row", "id": -1, "ids": [], "like": -1, "u_of": -1, "v_of": -1,
          "to": "window", "u_m": [], "u_centers_m": [1.7, 3.76, 5.8, 7.8], "w_m": 0.9,
          "v_m": [0.25, 0.75], "evidence": "observed", "views": ["F1", "V1"], "conf": 0.6,
          "why": "Basement windows with grilles visible in the plinth below each window axis."
        }
      ]
    },
    {
      "wall": 3, "visibility": "none",
      "description": "E-facing party wall against the neighbouring building, with no view. F3 shows a distant clock tower projected onto the plane, not this wall. No openings.",
      "rows": [], "edits": []
    },
    {
      "wall": 5, "visibility": "poor",
      "description": "W-facing party wall adjoining the white neighbouring building. F5 is mostly hatched and shows only the neighbour's roof and dormers. No openings can be identified.",
      "rows": [], "edits": []
    },
    {
      "wall": 6, "visibility": "none",
      "description": "W-facing party wall with no view. F6 shows the neighbouring roof with dormers and skylights, which do not belong to this wall. No openings.",
      "rows": [], "edits": []
    },
    {
      "wall": 7, "visibility": "poor",
      "description": "E-facing party wall toward the neighbour. F7 shows a distant church tower with a clock and a balustrade, mis-projected from the oblique images, not this wall. No openings.",
      "rows": [], "edits": []
    }
  ]
}
\end{lstlisting}